%% file: main.tex
\documentclass[runningheads]{llncs}
\usepackage[T1]{fontenc}
\usepackage{graphicx}
\usepackage{booktabs}
\usepackage[misc]{ifsym}

\input{preamble}

\input{macros}

\begin{document}

\title{On the Evaluation of Blind Super-Resolution: What Lies Behind Superior Results?}

\titlerunning{On The Evaluation of Blind Super-Resolution}

\author{Quoc-Huy Le\inst{1} \and Duc-Phuong Doan-Ngo\inst{1} (\Letter) \and Thanh-Dang Diep\inst{1} \and \\ Xuan Giang Bui\inst{1} \and Manh-Thin Nguyen\inst{1,2} \and Nam Thoai\inst{1,2,3}}

\authorrunning{Quoc-Huy Le et al.}

\institute{Faculty of Computer Science and Engineering, \and High Performance Computing Laboratory, and \\
\and Advanced Institute of Interdisciplinary Science and Technology,\\
Ho Chi Minh City University of Technology (HCMUT), VNU-HCM,\\ Ho Chi Minh City, Vietnam
\email{\{huy.lewir,dndphuong,dang,xuangiang,nmthin,namthoai\}@hcmut.edu.vn}
}

\toctitle{On the Evaluation of Blind Super-Resolution: What Lies Behind Superior Results?}
\tocauthor{Quoc-Huy Le,Duc-Phuong Doan-Ngo,Thanh-Dang Diep,Xuan Giang Bui,Manh-Thin Nguyen,Nam Thoai}

\maketitle              % typeset the header of the contribution

\input{sec/0_abstract.tex}
\input{sec/1_intro.tex}
\input{sec/2_performance_aspects.tex}
\input{sec/3_analysis.tex}
\input{sec/4_benchmarking_framework.tex}
\input{sec/5_conclusion.tex}

\bibliographystyle{splncs04}
\bibliography{mybibliography}

\input{sec/appendix.tex}
\end{document}

%% file: preamble.tex
\usepackage{multirow}
\usepackage{booktabs}
\usepackage[table,xcdraw]{xcolor}
\usepackage{arydshln}
\usepackage{colortbl}
\usepackage{adjustbox}
\usepackage{tabularray}
\usepackage{hhline}
\usepackage{pifont}
\usepackage{tikz}
\usepackage[framemethod=tikz]{mdframed}
\usepackage{amsmath}
\usepackage{amssymb}

\usepackage{comment}
\usepackage{hyperref}
\usepackage{cleveref}
\usepackage{threeparttable}

%% file: macros.tex
\newcommand{\cmark}{\textcolor{green!60!black}{\ding{51}}}
\newcommand{\xmark}{\textcolor{red!80!black}{\ding{55}}}
\definecolor{Sprout}{rgb}{0.713,0.843,0.658}
\definecolor{Perano}{rgb}{0.682,0.776,0.937}
\definecolor{Alto}{rgb}{0.85,0.85,0.85}

\mdfdefinestyle{mpdframe}{
    frametitlebackgroundcolor   =black!15,
    frametitlerule              =true,
    roundcorner                 =5pt,
    middlelinewidth             =1pt,
    innermargin                 =0cm,
    outermargin                 =0cm,
    innerleftmargin             =0.3cm,
    innerrightmargin            =0.3cm,
    innertopmargin              =0.3cm,
    innerbottommargin           =0.3cm
}

\newcommand{\supplementarytitle}[1]{%
    \vskip .1cm
    \begin{center}
        {\Large\bfseries\boldmath
         \pretolerance=10000
         #1\par}
        \vskip .1cm
    \end{center}
}

%% file: sec/0_abstract.tex
\begin{abstract}
Blind super-resolution (SR) aims to restore a high-resolution image from the low-resolution input under unknown degradations. Owing to its wide applicability in various real-world scenarios, it remains one of the most attractive research problems. Numerous methods have been proposed, demonstrating superior performance on benchmark datasets. However, the evaluations of existing methods exhibit several limitations. First, their evaluations lack coverage of different performance aspects and provide inadequate experimental analysis. Second, they are conducted under inconsistent conditions (e.g., varying benchmark datasets), resulting in unfair comparisons among methods. Finally, although a few studies have conducted performance analyses, they focus on redundant experimental benchmarks and fail to identify the gaps between academic research and real-world applications. Consequently, the absence of thorough evaluation hinders the practical deployment of state-of-the-art methods. To address these issues, we conduct a comprehensive theoretical analysis and provide an in-depth benchmarking framework for blind SR across multiple factors affecting the output image quality and computational efficiency. Our study clarifies ambiguities in previously reported results and provides valuable insights into model performance in blind SR, facilitating future research and real-world deployment.

\keywords{Super-Resolution  \and Blind Super-Resolution \and Benchmarking \and Performance Evaluation.}
\end{abstract}

%% file: sec/1_intro.tex
\section{Introduction}
Single-image super-resolution (SISR) aims to reconstruct a high-resolution (HR) image from its low-resolution (LR) counterpart. Early SISR methods~\cite{dong2014learning,wang2018esrgan} have been proposed based on various architectures and achieved superior results. However, these methods assume known degradation conditions and are therefore called non-blind SR, making them impractical in real-world scenarios. Thus, blind SR has emerged as a promising research direction in recent years, aiming to handle unknown degradations in LR images. Despite notable improvements, applying blind SR models to practical applications remains challenging~\cite{liu2022blind}. In particular, most previous works are non-performance-centric studies that focus on proposing new methods, resulting in (i) difficulty in selecting appropriate models for real-world applications due to inconsistent evaluations across studies and (ii) limited reflection of real-world performance due to incomplete evaluation across performance aspects. Although performance-centric studies~\cite{van2007performance,yang2014single,thapa2016performance,de2023evaluating} attempt to conduct performance evaluations, several limitations still remain, as summarized in Tab.~\ref{tab:performance-centric-comparison}: (i) overlooking degradation estimation, the core stage of blind SR; (ii) limited diversity of degradation conditions; (iii) insufficient evaluation metrics; and (iv) lack of computational analysis for practical deployment\footnote{See Sec.~A in the Supplementary Material (SM) for detailed limitations.}. 
Note that, while recent transformer-based~\cite{liang2021swinir} or diffusion-based~\cite{lu2025boosting} methods have achieved remarkable performance, their computational requirements remain considerably higher than those of CNN-based methods. Consequently, this study concentrates exclusively on CNN-based methods, which are more suitable for practical deployment in resource-constrained environments.

\begin{table}[t]
\centering
\caption{Comparison of performance-centric studies across different aspects.}
\label{tab:performance-centric-comparison}
\begin{threeparttable}
\begin{adjustbox}{max width=\textwidth}
\begin{tblr}{
  row{1} = {Sprout,c,font=\bfseries},
  row{2} = {Perano,c},
  cell{1}{1} = {r=2}{},
  cell{1}{2} = {r=2}{},
  cell{1}{3} = {r=2}{},
  cell{1}{4} = {c=2}{},
  cell{1}{6} = {c=3}{},
  cell{1}{9} = {c=2}{},
  cell{1}{11} = {c=2}{},
  cell{3}{1} = {c},
  cell{3}{3} = {c},
  cell{3}{4} = {c},
  cell{3}{5} = {c},
  cell{3}{6} = {c},
  cell{3}{7} = {c},
  cell{3}{8} = {c},
  cell{3}{9} = {c},
  cell{3}{10} = {c},
  cell{3}{11} = {c},
  cell{3}{12} = {c},
  cell{4}{1} = {c},
  cell{4}{3} = {c},
  cell{4}{4} = {c},
  cell{4}{5} = {c},
  cell{4}{6} = {c},
  cell{4}{7} = {c},
  cell{4}{8} = {c},
  cell{4}{9} = {c},
  cell{4}{10} = {c},
  cell{4}{11} = {c},
  cell{4}{12} = {c},
  cell{5}{1} = {c},
  cell{5}{3} = {c},
  cell{5}{4} = {c},
  cell{5}{5} = {c},
  cell{5}{6} = {c},
  cell{5}{7} = {c},
  cell{5}{8} = {c},
  cell{5}{9} = {c},
  cell{5}{10} = {c},
  cell{5}{11} = {c},
  cell{5}{12} = {c},
  cell{6}{1} = {c},
  cell{6}{3} = {c},
  cell{6}{4} = {c},
  cell{6}{5} = {c},
  cell{6}{6} = {c},
  cell{6}{7} = {c},
  cell{6}{8} = {c},
  cell{6}{9} = {c},
  cell{6}{10} = {c},
  cell{6}{11} = {c},
  cell{6}{12} = {c},
  cell{7}{1} = {c,font=\bfseries\itshape},
  cell{7}{2} = {font=\bfseries\itshape},
  cell{7}{3} = {c,font=\bfseries\itshape},
  cell{7}{4} = {c},
  cell{7}{5} = {c},
  cell{7}{6} = {c},
  cell{7}{7} = {c},
  cell{7}{8} = {c},
  cell{7}{9} = {c},
  cell{7}{10} = {c},
  cell{7}{11} = {c},
  cell{7}{12} = {c},
  hlines = {dotted},
  vline{2-5,7,10,12} = {1}{},
  vline{5-12} = {2}{},
  vline{2-12} = {1-7}{},
  hline{1,3,8} = {-}{solid},
  hline{2} = {4-12}{solid},
}
Year & Study                                                                  & \# methods & Deg. Estimation       &                       & Deg. Conditions       &                       &                       & IQA                   &                       & Model Efficiency      &                       \\
     &                                                                        &            & Explicit              & Implicit              & Down.   & Classical & Random    & Dist.            & Perc.            & FLOPs                 & Infer. Time        \\
2007 & van Eekeren \textit{et al.}~\cite{van2007performance} & 6          & \xmark & \xmark & \xmark & \cmark & \xmark & \cmark & \xmark & \xmark & \xmark \\
2014 & Yang \textit{et al.}~\cite{yang2014single}            & 11         & \xmark & \xmark & \xmark & \cmark & \xmark & \cmark & \cmark & \xmark & \cmark \\
2016 & Thapa \textit{et al.}~\cite{thapa2016performance}     & 12         & \xmark & \xmark & \cmark & \xmark & \xmark & \cmark & \xmark & \xmark & \cmark \\
2023 & de Santiago J{\'u}nior~\cite{de2023evaluating}            & 5          & \xmark & \xmark & \cmark & \xmark & \cmark & \xmark & \cmark & \xmark & \xmark \\
Now  & Ours                                                                   & 13         & \cmark & \cmark & \cmark & \cmark & \cmark & \cmark & \cmark & \cmark & \cmark 
\end{tblr}
\end{adjustbox}

\begin{tablenotes}[flushleft]
\footnotesize
\item \emph{Abbreviations:} Deg. $=$ degradation; Down. $=$ downsampling only;
Classical $=$ classical degradation; Random $=$ random degradation;
Dist. $=$ distortion metrics; Perc. $=$ perceptual metrics;
Infer. Time $=$ inference time.
\end{tablenotes}

\end{threeparttable}
\end{table}

To address the above research gaps, we investigate previously unexplored aspects of state-of-the-art (SOTA) methods~\cite{luo2022deep,chen2023better,weng2024best}, leading to several research questions (RQs). First, existing blind SR methods can be categorized into explicit and implicit degradation estimation approaches, with implicit approaches reported to be less effective than explicit ones under classical degradations~\cite{khan2024idenet}. This motivates \textbf{RQ1}: \textit{How do explicit and implicit estimation approaches affect the output?}
%how each approach influences image quality across multiple degradations (RQ3). 
Second, previous studies typically adopt the same degradations for training and testing, resulting in high performance. However, they do not report results under other degradation conditions. Thus, we pose \textbf{RQ2}: \textit{How do different degradation conditions affect blind SR performance?}
%This raises concerns regarding the widespread adoption of MATLAB bicubic in SR research, as well as the performance of blind SR models under different degradations (RQ1). 
Third, although PSNR and SSIM are the most widely employed quantitative metrics for image quality assessment (IQA), they are not well aligned with human perception~\cite{yang2014single}.
This raises \textbf{RQ3}: \textit{How many critical aspects should be considered for IQA in benchmark?}
%This suggests that additional metrics should be considered for evaluation (RQ2). 
Finally, model efficiency and hardware adaptability are often overlooked in the prior studies. Only a few works have reported execution time but have provided no further analysis, despite its importance for resource-constrained applications and the real-time requirements of blind SR. We therefore aim to investigate \textbf{RQ4}: \textit{Which factors influence computational performance?}
 
Our contributions are summarized as follows:
\begin{enumerate}
    \item We present a comprehensive theoretical analysis based on four RQs, establishing a solid foundation for performance evaluation (see Sec.~\ref{sec:performance-aspects}). To the best of our knowledge, this is the first study to analyze the impact of OpenCV bicubic degradation on image quality and the computational efficiency in blind SR. We further refine and complement existing analyses of degradation estimation and evaluation metrics.
    \item Through our experiments and findings in Sec.~\ref{sec:performance-analysis}, we expose what lies behind the reported superior results of SOTA models, which do not fully reflect their behavior in real-world scenarios. We not only verify the experimental results but also clarify aspects that prior studies did not explicitly report.
    \item Based on these findings, we construct a benchmarking framework to facilitate future research and practical deployment, covering the end-to-end pipeline for real-world model deployment (see Sec.~\ref{sec:benchmark-suite}). This framework effectively bridges the gap between academic research and real-world applications.
\end{enumerate}

%% file: sec/2_performance_aspects.tex
\section{Performance Aspects}
\label{sec:performance-aspects}
To address the aforementioned RQs, we reformulate them into a performance evaluation scheme consisting of four main aspects: (i) degradation estimation, (ii) degradation conditions, (iii) image quality assessment, and (iv) model efficiency.

\subsection{Degradation Estimation}
\label{subsec:theoretical-degradation-estimation}
Performance of blind SR strongly depends on the accuracy of the degradation estimation stage~\cite{gu2019blind}. Degradation estimation methods are generally divided into two groups, which are explicit and implicit strategies. In this study, we compare these approaches to investigate the performance gap existing between them.

\vspace{0.3em}
\noindent\textbf{Explicit Degradation Estimation.}
The explicit approach (e.g., DAN~\cite{huang2020unfolding}, MANet~\cite{liang2021mutual},  KOALAnet~\cite{kim2021koalanet}, and DCLS~\cite{luo2022deep}) typically consists of two distinct stages, including estimation and restoration. In particular, the estimation stage predicts degradation parameters (e.g., kernel $\sigma$, and noise level). Subsequently, the restoration stage utilizes both the input and the predicted parameters to generate the SR image. However, this approach often requires ground-truth degradation parameters during training and is not designed to learn the randomness of degradations in LR images. Therefore, this approach is particularly suitable for classical degradations modeled by Eq.~\ref{eq:classical-degradation}.

\begin{equation}
    y = (x\otimes k)\downarrow_s + n
    \label{eq:classical-degradation}
\end{equation}
where $x$ denotes the HR image, $\otimes$ represents the 2D convolution operation with a blur kernel $k$,  $\downarrow_s$ is a downsampling operator with scale factor $s$, $n$ represents the additive noise, and $y$ is the obtained LR image.

\noindent\textbf{Implicit Degradation Estimation.}
Unlike the explicit approach, the implicit approach models degradation either through representative feature learning (e.g., DASR~\cite{wang2021unsupervised}) or by capturing the distribution of training data using GAN-based networks (e.g., BSRGAN~\cite{zhang2021designing} and Real-ESRGAN~\cite{wang2021real}). It does not require the explicit prediction degradation parameters, which often span a wide range in real-world scenarios. Consequently, this approach is well suited for handling real-world degradations, where the degradation process is unknown. Nevertheless, it heavily depends on the diversity of degradation sets in the training data.

Prior work~\cite{khan2024idenet} reported that implicit approaches are less effective than explicit approaches in terms of PSNR and SSIM. However, the comparison was conducted only under classical degradation. As discussed above, the explicit approaches are better suited for classical degradation, whereas the implicit approaches are more flexible under real-world degradation. To ensure a fair comparison, we also evaluate these approaches under the random degradation setting described in Sec.~\ref{subsec:degradation-conditions}.

\subsection{Degradation Conditions} \label{subsec:degradation-conditions}
Degradation conditions play a crucial role in evaluating model performance, as they reveal both the strengths and weaknesses of a model. Accordingly, our strategy is to conduct evaluations under degradations of increasing complexity.

\vspace{0.3em}
\noindent\textbf{Downsampling Only.}
Over the past decades, various SR methods~\cite{yang2010image,dong2011image} have been developed and evaluated using MATLAB. To maintain consistency, SOTA methods also adopt MATLAB bicubic downsampling, facilitating a fair comparison. However, MATLAB has been widely used in academic research, whereas OpenCV dominates in industry and real-world applications~\cite{elsayed2019matlab}. Hence, it is reasonable to assume that the downsampling in OpenCV is more prevalent than that in MATLAB in the real world. Therefore, we also include OpenCV bicubic downsampling in this study. The cubic kernel~\cite{keys1981cubic} used in bicubic algorithm is given in Eq.~\ref{eq:cubic-kernel}. The bicubic implementations in MATLAB and OpenCV employ cubic kernels with different weighting parameters. MATLAB sets the kernel parameter $a$ to $-0.5$, whereas OpenCV uses $a=-0.75$. This setting produces different kernel shapes, making PSNR and SSIM values of OpenCV bicubic slightly lower than that in MATLAB. In contrast, MATLAB bicubic tends to yield higher PSNR and SSIM scores, leading to more favorable benchmark results. 
%We suggest that SR methods should be evaluated under a wider range of downsampling processes, rather than relying solely on MATLAB bicubic.
\begin{equation}
    W(x) = \begin{cases} 
        (a+2)|x|^3 - (a+3)|x|^2 + 1, & |x| < 1 \\ 
        a|x|^3 - 5a|x|^2 + 8a|x| - 4a, & 1 \le |x| < 2 \\ 
        0, & |x| \ge 2 
    \end{cases}
    \label{eq:cubic-kernel}
\end{equation}

\noindent\textbf{Downsampling with Blur.}
Previous works~\cite{gu2019blind,huang2020unfolding} have shown that the performance of blind SR methods highly depends on the accuracy of blur estimation. Following these works, we adopt MATLAB bicubic downsampling combined with two common blur kernels, including isotropic and anisotropic Gaussian kernels. These kernels are effective for modeling the majority of blur types found in real imaging systems~\cite{emad2022moesr}. The isotropic Gaussian kernel is defined as follows.
\begin{equation}
    G(x,y)=\frac {1}{2\pi \sigma ^{2}}\text{exp}(-{\frac {x^{2}+y^{2}}{2\sigma ^{2}}})
\end{equation}
where $\sigma^2$ denotes the kernel variance, $x$ and $y$ represent the spatial coordinates of a pixel. Owing to the single scale parameter $\sigma$, the isotropic kernel is uniform in all directions, producing a circularly symmetric smoothing effect.
To model more complex blur patterns, such as motion blur, the anisotropic Gaussian kernel is formulated as follows.
\begin{equation}
    G(\mathbf{x}) = 
    \frac{1}{2\pi |\Sigma|^{1/2}}
    \exp \left(-\frac{1}{2}\mathbf{x}^\intercal \mathbf{R}^{-1} \Sigma^{-1} \mathbf{R}^{-\intercal}\mathbf{x} \right),
\end{equation}
where
\[
\mathbf{x} =
\begin{bmatrix}
    x \\[2pt]
    y
\end{bmatrix},
\quad
\Sigma =
\begin{bmatrix}
    \sigma_x^{2} & 0 \\[4pt]
    0 & \sigma_y^{2}
\end{bmatrix},
\quad
\mathbf{R} =
\begin{bmatrix}
    \cos\theta & -\sin\theta \\
    \sin\theta & \cos\theta 
\end{bmatrix}.
\]
Here, $\sigma_x^2$ and $\sigma_y^2$ control the extent of smoothing along the two axes, while $\theta$ specifies the orientation of the kernel in the image plane. As a result, the anisotropic kernel exhibits an elliptical spread, approximating motion blur effects.

\vspace{0.3em}
\noindent\textbf{Random Degradation.}
The classical degradation model, which is described in Eq.~\ref{eq:classical-degradation}, often fails to account for complex artifacts in real-world scenarios, where the degradation process is unknown. Despite its importance, real-world degradation has received limited attention in the literature.
Therefore, we employ the degradation model proposed by Zhang \textit{et al.} \cite{zhang2021designing} in our benchmark, which applies random shuffling strategy for degradation operations. Nevertheless, in this case, we evaluate only the generalization ability of SR methods, as this degradation model produces complex patterns that rarely occur in practice. To further validate the model performance and our assumption in Section~\ref{subsec:theoretical-degradation-estimation} that implicit methods are more effective than explicit ones under random degradations, we also include a real-world dataset introduced in~\cite{wei2020component} rather than relying solely on synthetic degradations. This dataset consists of LR-HR image pairs captured from five DSLR cameras, covering a variety of indoor and outdoor scenes.

\subsection{Image Quality Assessment}
\label{subsec:image-quality-assessment}
To assess image quality, quantitative metrics are essential to ensure objectivity and applicability to large benchmark datasets. Although PSNR and SSIM are widely used as standard evaluation metrics, they are not well aligned with human visual perception~\cite{yang2014single}. Therefore, we additionally employ LPIPS and NIQE to better reflect perceptual quality. Following~\cite{blau2018perception}, these metrics can be categorized into two groups, including distortion metrics (i.e., PSNR, SSIM) and perceptual metrics (i.e., LPIPS, NIQE). Note that LPIPS is a full-reference perceptual metric, while NIQE is a no-reference perceptual metric.

\vspace{0.3em}
\noindent\textbf{Distortion Metrics.}
PSNR measures the ratio between the maximum signal intensity and the magnitude of the reconstruction error, implicitly assuming that lower distortion corresponds to higher perceptual quality. Higher PSNR values indicate better reconstruction accuracy. The formulation is given below.
\begin{equation}
    PSNR = 10\times log_{10}(\frac{(L - 1)^2}{MSE})
    \label{eq:psnr}
\end{equation}
where $L$ denotes the maximum possible pixel intensity value. MSE represents the Mean Squared Error between the original image and the reconstructed image. Because PSNR relies on pixel-wise comparison, it has several limitations. It has been reported that different degradation types applied to the same image may produce the same MSE values, despite causing structural changes~\cite{wang2009mean}.

Rather than computing direct pixel-wise differences, SSIM~\cite{wang2004image} computes the pixel statistics based on three fundamental components of visual quality, namely luminance, contrast, and structure. SSIM is computed between two local image patches $x$ and $y$ of equal size, extracted from corresponding spatial locations in two images. SSIM is defined as follows.
\begin{equation}
    SSIM(x, y)=\frac{(2\mu_x\mu_y + C_1)(2\sigma_{xy}+C_2)}{(\mu_x^2+\mu_y^2+C_1)(\sigma_x^2+\sigma_y^2+C_2)}
\end{equation}
where  $\mu_x,\mu_y$ denote the mean intensities of patches $x$ and $y$, respectively; $\sigma_x^2,\sigma_y^2$ represent their variances; and $\sigma_{xy}$ denotes their covariance. The $C_1$ and $C_2$ constants are stabilization terms that prevent numerical instabilities in regions of low contrast. The SSIM score ranges from $-1$ to $1$, with a value of $1$ indicating perfect structural similarity, and vice versa.

SSIM is designed to evaluate structural similarity, which is more consistent with human visual system than PSNR~\cite{wang2004image}. However, \cite{hore2010image,dosselmann2011comprehensive} provide evidence of a strong correlation between PSNR and SSIM, indicating that PSNR can be predicted from SSIM and vice versa. Consequently, the gap between distortion metrics and human perception remains substantial.

\vspace{0.3em}
\noindent\textbf{Perceptual Metrics.}
Features extracted from deep neural activations can serve as perceptual metrics, as they compare images in high-level feature space that correlate with human perception~\cite{zhang2018unreasonable}.
Therefore, LPIPS measures the distance between feature representations extracted from a pretrained neural network (e.g., VGG~\cite{simonyan2014very} or AlexNet~\cite{krizhevsky2012imagenet}), which can be expressed as follows.
\begin{equation}
    LPIPS(x, x_0) = \sum_l \frac{1}{H_lW_l}\sum_{h,w}\parallel w_l \odot (\hat{y}^l_{hw} - \hat{y}^l_{0hw})\parallel^2_2
    \label{eq:lpips}
\end{equation}
where $x$ and $x_0$ are two image patches; $\hat{y}^l$ and $\hat{y}^l_{0}$ denote the representations extracted from $l$-th layer and normalized along the channel dimension. The activations are channel-wise scaled by a learnable weight vector $w^l$. A lower LPIPS value indicates better perceptual similarity. Despite its effectiveness, LPIPS is sensitive to adversarial samples, where small perturbations invisible to humans can trick the model~\cite{ghazanfari2023r}.

All aforementioned metrics are full-reference metrics, which require ground-truth images for comparison. For real-world datasets, ground-truth images are not available, necessitating the use of no-reference metrics for evaluation. Therefore, we adopt NIQE~\cite{mittal2012making} as a no-reference metric in our experiments. NIQE is based on features derived from natural scene statistics (NSS). It computes the distance between two multivariate Gaussian distributions. However, its features are based on NSS rather than deep neural representations. Consequently, it evaluates whether the SR image conforms to natural image statistics based on low-level features. It is defined as,
\begin{equation}
    NIQE = \sqrt{(v_1-v_2)^T(\frac{\Sigma_1 + \Sigma_2}{2})^{-1}(v_1 - v_2)}
\end{equation}
where $v_1, \Sigma_1$ denote the mean vector and covariance matrix of the natural multivariate Gaussian model, while $v_2, \Sigma_2$ are those estimated from the distorted image. A lower NIQE score indicates that the distorted is closer to natural image statistics, implying better perceptual quality. However, NIQE uses a global multivariate Gaussian model to evaluate an image, causing useful local information to be lost. Therefore, it typically overlooks local distorted artifacts~\cite{zhang2015feature}.

Blau \textit{et al.}~\cite{blau2018perception} demonstrate a trade-off between distortion and perceptual quality, indicating that algorithms cannot simultaneously optimize pixel-wise fidelity and perceptual realism. Therefore, both distortion and perceptual metrics are employed in this study to provide a comprehensive evaluation of SR models.

\subsection{Model Efficiency}
Beyond image quality, model efficiency is also a key factor in practical applications due to real-time requirements. Therefore, we conduct a benchmark from this perspective by computing number of FLOPs and measuring inference time.

\vspace{0.3em}
\noindent\textbf{Floating-Point Operations.}
FLOPs quantify the number of arithmetic operations required for a single forward pass (i.e., inference) or both forward and backward passes (i.e., training), providing a hardware-independent measure of computational cost. In deep learning, FLOPs are commonly used to assess the computational cost of neural network and to compare the efficiency of different architectures, especially during deployment. In particular, models with high FLOPs typically require GPUs with many CUDA or Tensor cores, whereas models with low FLOPs are less compute-bound. In this study, FLOPs are calculated only for the forward pass, as we focus on inference performance, which is critical for real-time applications where speed plays a vital role.

\vspace{0.3em}
\noindent\textbf{Inference Time.}
In contrast to FLOPs, inference time provides a in-depth picture of the comparison between various hardware platforms and reflects the actual execution latency from input to output. It is affected by multiple factors, including model architecture, hardware configuration, and software optimizations; which are not reflected by FLOP evaluation. Consequently, a model with fewer FLOPs may not achieve lower latency. For example, many I/O accesses or data transfers between the CPU and GPU can introduce significant overhead, resulting in worse performance even though the model has low FLOPs. To provide more realistic assessment, we measure inference time and analyze its relationship with FLOPs.

%% file: sec/3_analysis.tex
\section[Performance Analysis]{Performance Analysis\footnote{Detailed experimental settings are provided in Sec.~B of the SM.\\ Our benchmark code is available at \href{https://github.com/hpcc-hcmut/BlindSR-Benchmark}{Github}}.}
\label{sec:performance-analysis}
%%%%%%%%%%%%%%%%%%%%%%%%%%%%%%%%%%%%%
% \footnotetext{Detailed experimental setup are provided in the supplementary material.}

% Our experiments are conducted under four main performance aspects on four standard datasets, including Set5, Set14, BSD100, and Urban100\footnote{See Sec.~B in the SM for detailed experimental setup.}.
% %%%%%%%%%%%%%%%%%%%%%%%%%%%%%%%%%%%%
\subsection{Degradation Estimation}
\label{sec:analysis-degradation-estimation}
\begin{figure}[t]
\centering
\includegraphics[width=1\textwidth]{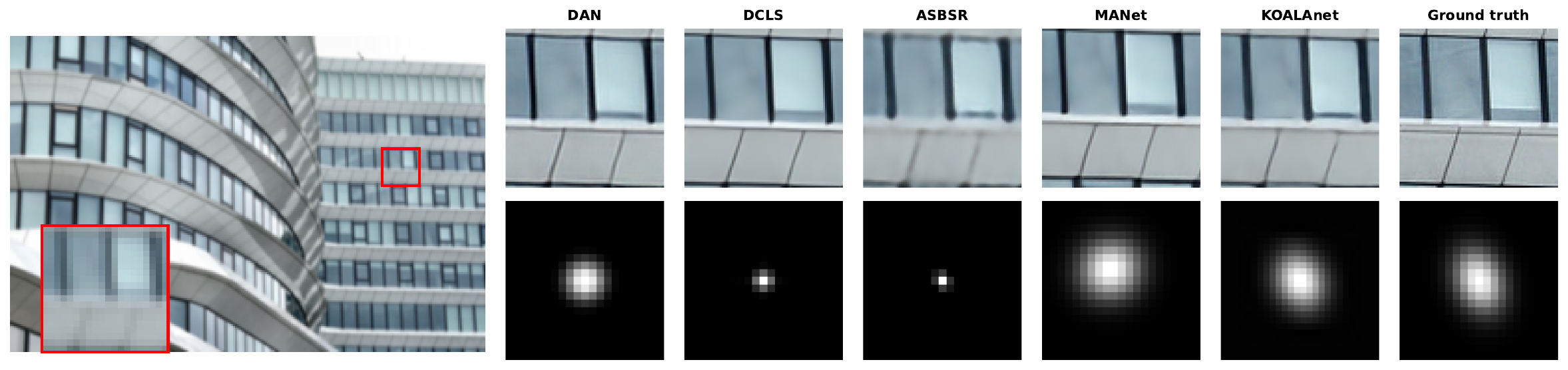}
\includegraphics[width=1\textwidth]{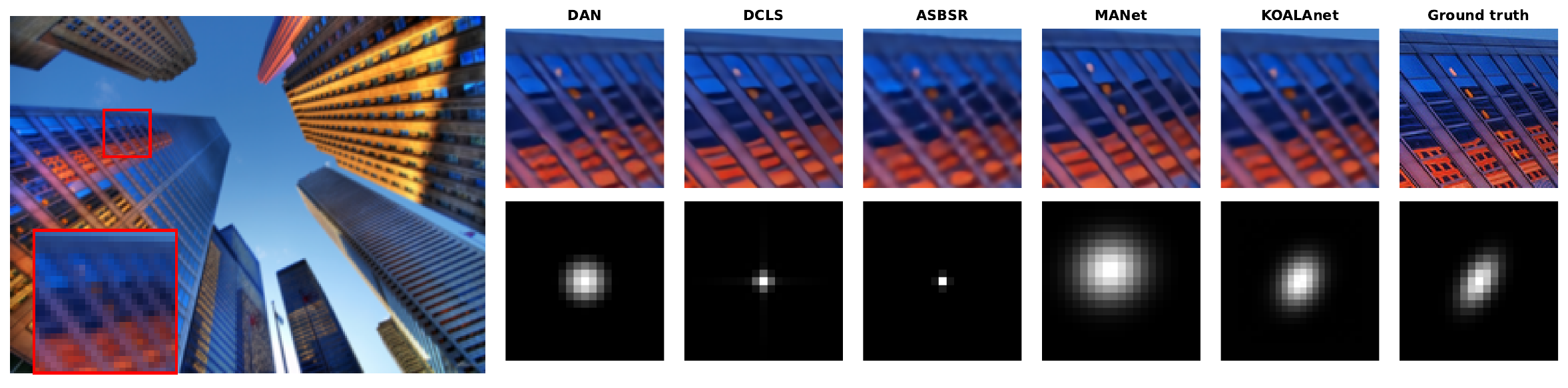}
\caption{Quantitative comparison of outputs produced by explicit degradation estimation methods on MATLAB bicubic downsampling. KOALAnet predicts the kernel closest to the ground truth among all compared methods.} \label{fig:explicit-results}
\end{figure}

\textbf{Explicit Method Comparison.} First, we compare the performance of explicit degradation estimation approaches to identify the best-performing method. The SR outputs and their corresponding predicted kernels are presented in Fig.~\ref{fig:explicit-results}. KOALAnet~\cite{kim2021koalanet} perceptually yields the most accurate kernel prediction, closely matching the ground truth. In contrast, ASBSR~\cite{weng2024best} fails to estimate blur kernels, resulting in blurry images. Note that DCLS~\cite{luo2022deep} produces high-quality visual results despite significant discrepancies between its predicted and ground-truth kernels, as its kernels are reformulated into the LR space rather than the HR space. Based on these results, we then compare KOALAnet with other implicit approaches, as it achieves the most accurate kernel prediction and the most stable performance across conditions (see Sec.~\ref{subsec:analysis-degradation-conditions}).

\vspace{0.3em}
\noindent\textbf{Explicit vs. Implicit Methods.} Tab.~\ref{tab:explicit-vs-implicit} presents quantitative results between explicit and implicit estimation methods. Since BSRNet/BSRGAN~\cite{zhang2021designing} and Real-ESRNet/Real-ESRGAN~\cite{wang2021real} are trained on a complex degradation model, they obtain the best performance. Compared to KOALAnet, they yield improvements of 1.25--1.70\,dB in PSNR and 0.0650--0.0974 in SSIM. Besides, although DASR~\cite{wang2021unsupervised} is trained only on anisotropic Gaussian kernels, it still achieves performance comparable to KOALAnet. In general, in terms of LPIPS and NIQE, DASR even yields slightly better results. For instance, on datasets containing rich structural details, such as Set14, DASR achieves lower LPIPS and NIQE scores, with reductions of 2.43\,\% (LPIPS) and 5.65\,\% (NIQE). These results indicate that implicit approaches generate results better aligned with human perception than explicit approaches under complex degradations.

\begin{figure}[t]
\centering
\includegraphics[width=\textwidth]{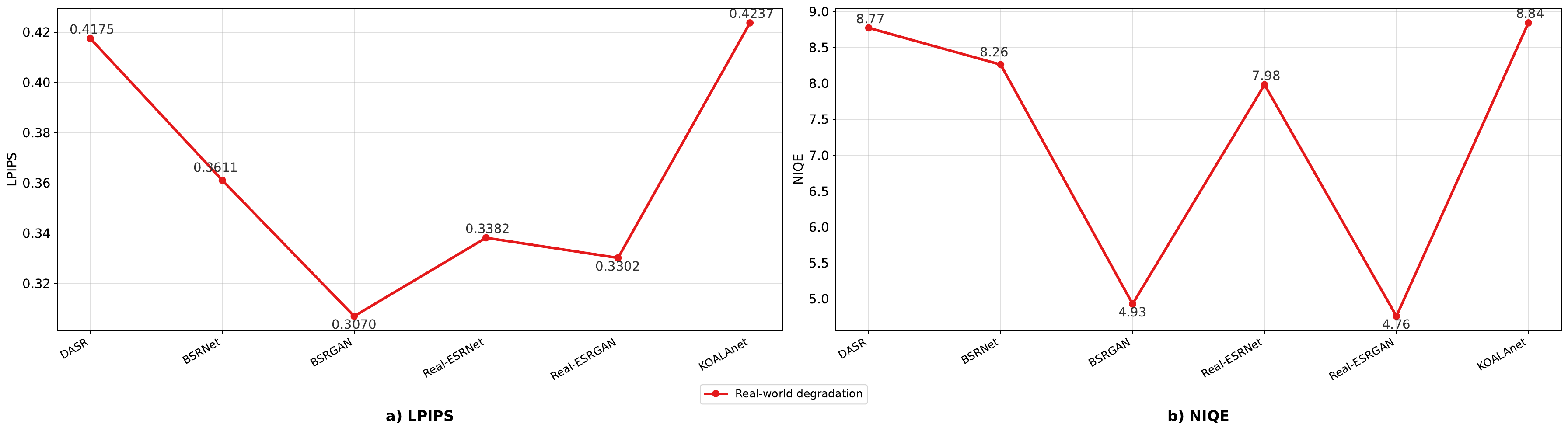}
\caption{LPIPS and NIQE comparison on the DRealSR dataset. Implicit degradation estimation methods achieve better results than the explicit approach (i.e., KOALAnet), indicating better visual quality.}
\label{fig:lpips-niqe-on-drealsr}
\end{figure}

We also conduct a comparison on the real-world dataset mentioned in Sec.~\ref{subsec:analysis-degradation-conditions} (i.e., DRealSR~\cite{wei2020component}) to strengthen our argument. To reduce redundant computations without affecting the benchmark results, the LR and HR images in this dataset are center-cropped to resolutions of $512\times 512$ and $2048\times 2048$ before evaluation. Fig.~\ref{fig:lpips-niqe-on-drealsr} shows the LPIPS and NIQE results of the comapred methods on the DRealSR dataset. On this real-world dataset, the implicit estimation methods continue to obtain lower values than the explicit method (i.e., KOALAnet) in both LPIPS and NIQE, which means superior perceptual quality. For example, DASR reduces LPIPS and NIQE by 1.16\,\% and 0.79\,\% relative to KOALAnet. Together with the observations on the synthetic datasets, these results under random degradation settings demonstrate that implicit methods are more effective than explicit approaches for handling such degradation conditions.

\begin{table}[!t]
\centering
\caption{Quantitative comparison under random degradation setting, comparing KOALAnet (explicit degradation estimation) with other implicit methods. The best and second-best results are highlighted in red and blue, respectively (the same convention applies to all other tables).}
\begin{adjustbox}{max width=\textwidth}
\begin{tblr}{
    row{1} = {Sprout,font=\bfseries},
  row{2} = {Perano,c},
  cell{1}{1} = {r=2}{},
  cell{1}{2} = {c=4}{0.194\linewidth,c},
  cell{1}{6} = {c=4}{0.194\linewidth,c},
  cell{1}{10} = {c=4}{0.194\linewidth,c},
  cell{1}{14} = {c=4}{0.192\linewidth,c},
  cell{3}{2} = {c},
  cell{3}{3} = {c},
  cell{3}{4} = {c},
  cell{3}{5} = {c},
  cell{3}{6} = {c},
  cell{3}{7} = {c},
  cell{3}{8} = {c},
  cell{3}{9} = {c},
  cell{3}{10} = {c},
  cell{3}{11} = {c},
  cell{3}{12} = {c},
  cell{3}{13} = {c},
  cell{3}{14} = {c},
  cell{3}{15} = {c},
  cell{3}{16} = {c},
  cell{3}{17} = {c},
  cell{4}{2} = {c,fg=red},
  cell{4}{3} = {c,fg=red},
  cell{4}{4} = {c},
  cell{4}{5} = {c},
  cell{4}{6} = {c,fg=red},
  cell{4}{7} = {c,fg=red},
  cell{4}{8} = {c},
  cell{4}{9} = {c},
  cell{4}{10} = {c,fg=red},
  cell{4}{11} = {c,fg=red},
  cell{4}{12} = {c},
  cell{4}{13} = {c},
  cell{4}{14} = {c,fg=red},
  cell{4}{15} = {c,fg=red},
  cell{4}{16} = {c},
  cell{4}{17} = {c},
  cell{5}{2} = {c},
  cell{5}{3} = {c},
  cell{5}{4} = {c,fg=red},
  cell{5}{5} = {c,fg=blue},
  cell{5}{6} = {c,fg=blue},
  cell{5}{7} = {c},
  cell{5}{8} = {c,fg=red},
  cell{5}{9} = {c,fg=red},
  cell{5}{10} = {c},
  cell{5}{11} = {c},
  cell{5}{12} = {c,fg=red},
  cell{5}{13} = {c,fg=red},
  cell{5}{14} = {c,fg=blue},
  cell{5}{15} = {c},
  cell{5}{16} = {c,fg=red},
  cell{5}{17} = {c,fg=red},
  cell{6}{2} = {c},
  cell{6}{3} = {c,fg=blue},
  cell{6}{4} = {c},
  cell{6}{5} = {c},
  cell{6}{6} = {c},
  cell{6}{7} = {c,fg=blue},
  cell{6}{8} = {c},
  cell{6}{9} = {c},
  cell{6}{10} = {c,fg=blue},
  cell{6}{11} = {c,fg=blue},
  cell{6}{12} = {c},
  cell{6}{13} = {c},
  cell{6}{14} = {c},
  cell{6}{15} = {c,fg=blue},
  cell{6}{16} = {c},
  cell{6}{17} = {c},
  cell{7}{2} = {c},
  cell{7}{3} = {c},
  cell{7}{4} = {c,fg=blue},
  cell{7}{5} = {c,fg=red},
  cell{7}{6} = {c},
  cell{7}{7} = {c},
  cell{7}{8} = {c,fg=blue},
  cell{7}{9} = {c,fg=blue},
  cell{7}{10} = {c},
  cell{7}{11} = {c},
  cell{7}{12} = {c,fg=blue},
  cell{7}{13} = {c,fg=red},
  cell{7}{14} = {c},
  cell{7}{15} = {c},
  cell{7}{16} = {c,fg=blue},
  cell{7}{17} = {c,fg=blue},
  cell{8}{2} = {c,fg=blue},
  cell{8}{3} = {c},
  cell{8}{4} = {c},
  cell{8}{5} = {c},
  cell{8}{6} = {c},
  cell{8}{7} = {c},
  cell{8}{8} = {c},
  cell{8}{9} = {c},
  cell{8}{10} = {c},
  cell{8}{11} = {c},
  cell{8}{12} = {c},
  cell{8}{13} = {c},
  cell{8}{14} = {c},
  cell{8}{15} = {c},
  cell{8}{16} = {c},
  cell{8}{17} = {c},
  vline{2-3,7,11} = {1}{},
  vline{6,10,14} = {2}{},
  vline{2,6,10,14} = {1-8}{},
  hline{1,9} = {-}{0.08em},
  hline{2-3} = {2-16}{},
  hline{2-3} = {17}{},
  hline{3} = {1}{},
  hline{4-8} = {-}{dotted},
}
\textbf{Method} & \textbf{Set 5} &        &        &       & \textbf{Set 14} &        &        &       & \textbf{BSD100} &        &        &       & \textbf{Urban100} &        &        &      \\
                & PSNR           & SSIM   & LPIPS  & NIQE  & PSNR            & SSIM   & LPIPS  & NIQE  & PSNR            & SSIM   & LPIPS  & NIQE  & PSNR              & SSIM   & LPIPS  & NIQE \\
DASR~\cite{wang2021unsupervised}            & 26.51          & 0.7329 & 0.4124 & 10.66 & 22.23           & 0.5182 & 0.6426 & 9.85  & 22.62           & 0.4800 & 0.7601 & 10.17 & 19.78             & 0.4593 & 0.7563 & 9.54 \\
BSRNet~\cite{zhang2021designing}          & 28.25 & 0.8093 & 0.2910 & 9.81  & 24.04  & 0.6174 & 0.4863 & 8.85  & 23.95  & 0.5642 & 0.6215 & 9.57  & 21.32    & 0.5696 & 0.5169 & 7.72 \\
BSRGAN~\cite{zhang2021designing}          & 26.37 & 0.7570 & 0.2064 & 6.81  & 23.23  & 0.5711 & 0.3425 & 4.87  & 23.02  & 0.5071 & 0.4128 & 4.33  & 20.52    & 0.5238 & 0.3842 & 4.19 \\
Real-ESRNet~\cite{wang2021real}     & 26.72          & 0.7902 & 0.3141 & 11.02 & 23.10           & 0.5992 & 0.5147 & 9.13  & 23.23           & 0.5517 & 0.6375 & 9.61  & 20.38             & 0.5496 & 0.5431 & 7.91 \\
Real-ESRGAN~\cite{wang2021real}     & 24.58          & 0.7344 & 0.2440 & 6.08  & 21.97           & 0.5449 & 0.3973 & 4.95  & 21.97           & 0.4781 & 0.4635 & 4.73  & 19.08             & 0.4897 & 0.4038 & 4.28 \\
KOALAnet~\cite{kim2021koalanet}        & 26.79          & 0.7438 & 0.4166 & 10.62 & 22.34           & 0.5357 & 0.6586 & 10.44 & 22.70           & 0.4992 & 0.7588 & 10.90 & 19.84             & 0.4722 & 0.7653 & 9.93 
\end{tblr}
\end{adjustbox}
\label{tab:explicit-vs-implicit}
\end{table}

Incomplete comparisons between explicit and implicit methods in previous studies~\cite{khan2024idenet} have led to implicit approaches being underrated. Our results demonstrate that implicit approaches are more suitable for addressing real-world problems with complex and unknown degradations. Given the theoretical analysis in Sec.~\ref{subsec:theoretical-degradation-estimation} and these results, implicit approaches represent a promising direction for future research to address real-world degradations.

% \newpage
\begin{mdframed}[style=mpdframe,frametitle=Findings -- RQ1]
The performance of explicit degradation estimation approaches strongly depends on predicted degradation parameters. Therefore, they are suited for classical degradation models. In contrast, implicit degradation estimation approaches produce satisfactory results under complex degradations, even outperforming explicit approaches.
\end{mdframed}

\subsection{Degradation Conditions}
\label{subsec:analysis-degradation-conditions}
\begin{figure}[t]
\centering
\includegraphics[width=\textwidth]{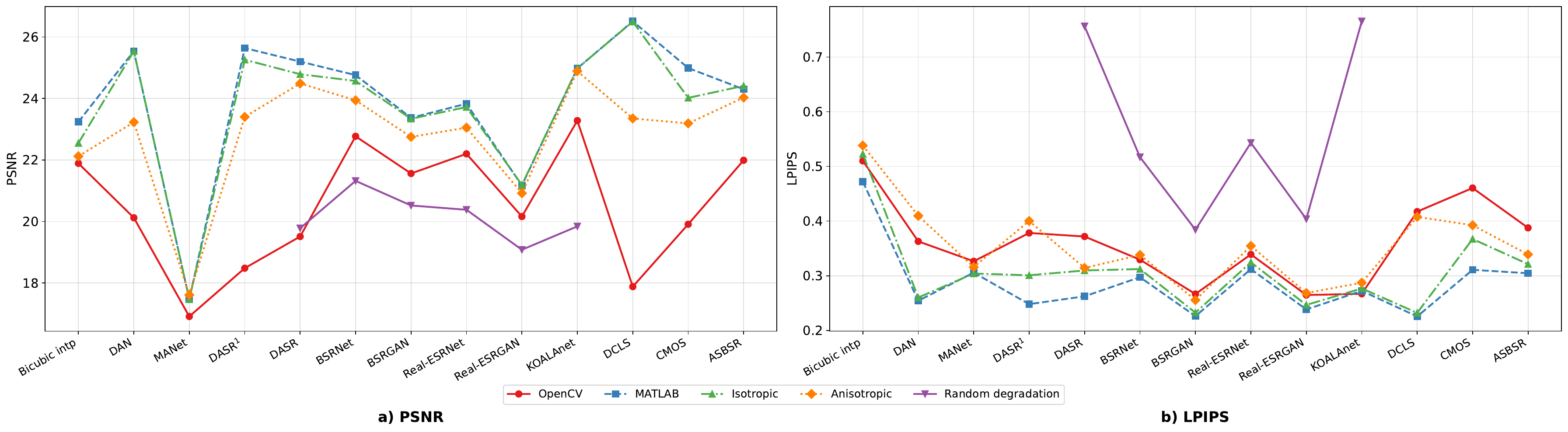}
\caption{PSNR and LPIPS comparison on the Urban100 dataset. OpenCV and MATLAB denote downsampling using OpenCV and MATLAB, respectively; isotropic and anisotropic refer to MATLAB downsampling with the corresponding blur kernels. DASR is trained with isotropic and anisotropic Gaussian kernels, denoted by DASR$^1$ and DASR$^2$. Not all methods are evaluated under random degradation. Most methods perform substantially worse under OpenCV bicubic downsampling, indicating limited robustness to degradation mismatch.}
\label{fig:psnr-lpips-on-urban100}
\end{figure}

We compare numerous SOTA methods under five degradation settings defined in Sec.~\ref{subsec:degradation-conditions}. Fig.~\ref{fig:psnr-lpips-on-urban100}(a) shows a comparison of PSNR values on Urban100 dataset under these degradation settings. Most methods yield promising results under MATLAB downsampling conditions (i.e., MATLAB-based bicubic, isotropic, and anisotropic). Nevertheless, MANet exhibits a significant performance decline compared to other methods. This issue arises because MANet was trained under nearest-neighbor downsampling, leading to a performance drop when bicubic is applied during testing. In addition, most SR methods are optimized with $L1$ loss, encouraging them to fit a predefined downsampling process and achieve strong performance only for that specific degradation. We also evaluate MANet under the original nearest-neighbor downsampling setup and achieve satisfactory results (see Tab.~\ref{tab:quantitative-isotropic}).

A similar phenomenon is observed when the downsampling operation is changed from MATLAB bicubic to OpenCV bicubic, resulting in the substantial performance degradation across all the above methods. These methods tend to overfit to the predefined MATLAB bicubic downsampling setting. We further verify our assumption by visualizing results on LPIPS, which is discussed better than PSNR in perceptual level (see Sec.~\ref{subsec:image-quality-assessment}). As shown in Fig.~\ref{fig:psnr-lpips-on-urban100}(b), in most cases, LPIPS under downsampling in OpenCV is higher than that in MATLAB and isotropic Gaussian blur, indicating poorer performance.

These results reveal critical limitations in previous studies that are not adequately demonstrated by their experimental evidence. Although blind SR methods are designed to handle unknown degradations~\cite{gu2019blind}, our results indicate that these methods heavily rely on predefined degradation assumptions. As a result, they are not fully ``blind'' in practice as commonly claimed.

\begin{mdframed}[style=mpdframe,frametitle=Findings -- RQ2]
A slight change in degradation conditions can significantly affect the performance of SR methods due to degradation overfitting. To better address real-world scenarios, SR models should focus on a wider range of degradations rather than relying on classical degradation assumptions.
\end{mdframed}

%%%%%%%%%%%%%%%%%%%%%%%%%%%%%%%%%%%%%

\begin{table}[!t]
\centering
\caption{Quantitative comparison under isotropic Gaussian blur kernel. DASR is trained with isotropic and anisotropic Gaussian kernels, denoted as DASR$^1$ and DASR$^2$, respectively. MANet* denotes MANet tested with nearest-neighbor downsampling instead of MATLAB bicubic.}
\label{tab:quantitative-isotropic}
\begin{adjustbox}{max width=\textwidth}
\begin{tblr}{
  row{1} = {Sprout},
  row{2} = {Perano,c},
  cell{1}{1} = {r=2}{},
  cell{1}{2} = {c=4}{c},
  cell{1}{6} = {c=4}{c},
  cell{1}{10} = {c=4}{c},
  cell{1}{14} = {c=4}{c},
  cell{3}{2} = {c},
  cell{3}{3} = {c},
  cell{3}{4} = {c},
  cell{3}{5} = {c},
  cell{3}{6} = {c},
  cell{3}{7} = {c},
  cell{3}{8} = {c},
  cell{3}{9} = {c},
  cell{3}{10} = {c},
  cell{3}{11} = {c},
  cell{3}{12} = {c},
  cell{3}{13} = {c},
  cell{3}{14} = {c},
  cell{3}{15} = {c},
  cell{3}{16} = {c},
  cell{3}{17} = {c},
  cell{4}{2} = {c,fg=blue},
  cell{4}{3} = {c,fg=blue},
  cell{4}{4} = {c},
  cell{4}{5} = {c},
  cell{4}{6} = {c,fg=blue},
  cell{4}{7} = {c,fg=blue},
  cell{4}{8} = {c},
  cell{4}{9} = {c},
  cell{4}{10} = {c,fg=blue},
  cell{4}{11} = {c},
  cell{4}{12} = {c},
  cell{4}{13} = {c},
  cell{4}{14} = {c,fg=blue},
  cell{4}{15} = {c,fg=blue},
  cell{4}{16} = {c},
  cell{4}{17} = {c},
  cell{5}{2} = {Alto,c},
  cell{5}{3} = {Alto,c},
  cell{5}{4} = {c},
  cell{5}{5} = {c},
  cell{5}{6} = {Alto,c},
  cell{5}{7} = {Alto,c},
  cell{5}{8} = {c},
  cell{5}{9} = {c},
  cell{5}{10} = {Alto,c},
  cell{5}{11} = {Alto,c},
  cell{5}{12} = {c},
  cell{5}{13} = {c},
  cell{5}{14} = {Alto,c},
  cell{5}{15} = {Alto,c},
  cell{5}{16} = {c},
  cell{5}{17} = {c},
  cell{6}{2} = {c},
  cell{6}{3} = {c},
  cell{6}{4} = {c},
  cell{6}{5} = {c},
  cell{6}{6} = {c},
  cell{6}{7} = {c},
  cell{6}{8} = {c},
  cell{6}{9} = {c},
  cell{6}{10} = {c},
  cell{6}{11} = {c},
  cell{6}{12} = {c},
  cell{6}{13} = {c},
  cell{6}{14} = {c},
  cell{6}{15} = {c},
  cell{6}{16} = {c},
  cell{6}{17} = {c},
  cell{7}{2} = {c},
  cell{7}{3} = {c},
  cell{7}{4} = {c},
  cell{7}{5} = {c},
  cell{7}{6} = {c},
  cell{7}{7} = {c},
  cell{7}{8} = {c},
  cell{7}{9} = {c},
  cell{7}{10} = {c},
  cell{7}{11} = {c},
  cell{7}{12} = {c},
  cell{7}{13} = {c},
  cell{7}{14} = {c},
  cell{7}{15} = {c},
  cell{7}{16} = {c},
  cell{7}{17} = {c},
  cell{8}{2} = {c},
  cell{8}{3} = {c},
  cell{8}{4} = {c},
  cell{8}{5} = {c},
  cell{8}{6} = {c},
  cell{8}{7} = {c},
  cell{8}{8} = {c},
  cell{8}{9} = {c},
  cell{8}{10} = {c},
  cell{8}{11} = {c},
  cell{8}{12} = {c},
  cell{8}{13} = {c},
  cell{8}{14} = {c},
  cell{8}{15} = {c},
  cell{8}{16} = {c},
  cell{8}{17} = {c},
  cell{9}{2} = {c},
  cell{9}{3} = {c},
  cell{9}{4} = {c},
  cell{9}{5} = {c},
  cell{9}{6} = {c},
  cell{9}{7} = {c},
  cell{9}{8} = {c},
  cell{9}{9} = {c},
  cell{9}{10} = {c},
  cell{9}{11} = {c},
  cell{9}{12} = {c},
  cell{9}{13} = {c},
  cell{9}{14} = {c},
  cell{9}{15} = {c},
  cell{9}{16} = {c},
  cell{9}{17} = {c},
  cell{10}{2} = {c},
  cell{10}{3} = {c},
  cell{10}{4} = {c,fg=red},
  cell{10}{5} = {c,fg=blue},
  cell{10}{6} = {c},
  cell{10}{7} = {c},
  cell{10}{8} = {c,fg=red},
  cell{10}{9} = {c,fg=blue},
  cell{10}{10} = {c},
  cell{10}{11} = {c},
  cell{10}{12} = {c,fg=red},
  cell{10}{13} = {c,fg=blue},
  cell{10}{14} = {c},
  cell{10}{15} = {c},
  cell{10}{16} = {c,fg=blue},
  cell{10}{17} = {c,fg=blue},
  cell{11}{2} = {c},
  cell{11}{3} = {c},
  cell{11}{4} = {c},
  cell{11}{5} = {c},
  cell{11}{6} = {c},
  cell{11}{7} = {c},
  cell{11}{8} = {c},
  cell{11}{9} = {c},
  cell{11}{10} = {c},
  cell{11}{11} = {c},
  cell{11}{12} = {c},
  cell{11}{13} = {c},
  cell{11}{14} = {c},
  cell{11}{15} = {c},
  cell{11}{16} = {c},
  cell{11}{17} = {c},
  cell{12}{2} = {c},
  cell{12}{3} = {c},
  cell{12}{4} = {c},
  cell{12}{5} = {c,fg=red},
  cell{12}{6} = {c},
  cell{12}{7} = {c},
  cell{12}{8} = {c,fg=blue},
  cell{12}{9} = {c,fg=red},
  cell{12}{10} = {c},
  cell{12}{11} = {c},
  cell{12}{12} = {c,fg=blue},
  cell{12}{13} = {c,fg=red},
  cell{12}{14} = {c},
  cell{12}{15} = {c},
  cell{12}{16} = {c},
  cell{12}{17} = {c,fg=red},
  cell{13}{2} = {c},
  cell{13}{3} = {c},
  cell{13}{4} = {c},
  cell{13}{5} = {c},
  cell{13}{6} = {c},
  cell{13}{7} = {c},
  cell{13}{8} = {c},
  cell{13}{9} = {c},
  cell{13}{10} = {c},
  cell{13}{11} = {c,fg=blue},
  cell{13}{12} = {c},
  cell{13}{13} = {c},
  cell{13}{14} = {c},
  cell{13}{15} = {c},
  cell{13}{16} = {c},
  cell{13}{17} = {c},
  cell{14}{2} = {c,fg=red},
  cell{14}{3} = {c,fg=red},
  cell{14}{4} = {c,fg=blue},
  cell{14}{5} = {c},
  cell{14}{6} = {c,fg=red},
  cell{14}{7} = {c,fg=red},
  cell{14}{8} = {c},
  cell{14}{9} = {c},
  cell{14}{10} = {c,fg=red},
  cell{14}{11} = {c,fg=red},
  cell{14}{12} = {c},
  cell{14}{13} = {c},
  cell{14}{14} = {c,fg=red},
  cell{14}{15} = {c,fg=red},
  cell{14}{16} = {c,fg=red},
  cell{14}{17} = {c},
  cell{15}{2} = {c},
  cell{15}{3} = {c},
  cell{15}{4} = {c},
  cell{15}{5} = {c},
  cell{15}{6} = {c},
  cell{15}{7} = {c},
  cell{15}{8} = {c},
  cell{15}{9} = {c},
  cell{15}{10} = {c},
  cell{15}{11} = {c},
  cell{15}{12} = {c},
  cell{15}{13} = {c},
  cell{15}{14} = {c},
  cell{15}{15} = {c},
  cell{15}{16} = {c},
  cell{15}{17} = {c},
  cell{16}{2} = {c},
  cell{16}{3} = {c},
  cell{16}{4} = {c},
  cell{16}{5} = {c},
  cell{16}{6} = {c},
  cell{16}{7} = {c},
  cell{16}{8} = {c},
  cell{16}{9} = {c},
  cell{16}{10} = {c},
  cell{16}{11} = {c},
  cell{16}{12} = {c},
  cell{16}{13} = {c},
  cell{16}{14} = {c},
  cell{16}{15} = {c},
  cell{16}{16} = {c},
  cell{16}{17} = {c},
  vline{2-3,7,11} = {1}{},
  vline{6,10,14} = {2}{},
  vline{2,6,10,14} = {1-16}{},
  hline{1,17} = {-}{0.08em},
  hline{2} = {1-17}{},
  hline{3} = {-}{},
  hline{4-16} = {-}{dotted},
}
\textbf{Method} & \textbf{Set 5} &        &        &       & \textbf{Set 14} &        &        &      & \textbf{BSD100} &        &        &      & \textbf{Urban100} &        &        &      \\
                & PSNR           & SSIM   & LPIPS  & NIQE  & PSNR            & SSIM   & LPIPS  & NIQE & PSNR            & SSIM   & LPIPS  & NIQE & PSNR              & SSIM   & LPIPS  & NIQE \\
Bicubic intp~\cite{opencv_library}    & 27.39          & 0.8319 & 0.3849 & 9.12  & 25.12           & 0.7199 & 0.4878 & 8.66 & 25.17           & 0.6846 & 0.5824 & 8.86 & 22.55             & 0.6805 & 0.5226 & 8.04 \\
DAN~\cite{huang2020unfolding}             & 31.78          & 0.8950 & 0.2038 & 8.33  & 28.34           & 0.7901 & 0.3091 & 6.65 & 27.50           & 0.7449 & 0.4107 & 6.99 & 25.54             & 0.7808 & 0.2602 & 5.86 \\
MANet~\cite{liang2021mutual}           & 20.14          & 0.5463 & 0.2513 & 8.48  & 19.56           & 0.4589 & 0.3625 & 6.73 & 20.54           & 0.4402 & 0.4403 & 6.92 & 17.47             & 0.4029 & 0.3041 & 5.68 \\
MANet*~\cite{liang2021mutual}          & 31.62          & 0.8905 & 0.2025 & 7.89  & 28.17           & 0.7801 & 0.3165 & 6.51 & 27.42           & 0.7392 & 0.4096 & 6.74 & 25.48             & 0.7765 & 0.2590 & 5.69 \\
DASR$^1$~\cite{wang2021unsupervised}        & 31.78          & 0.8949 & 0.2090 & 7.91  & 27.24           & 0.7652 & 0.3289 & 7.07 & 27.43           & 0.7388 & 0.4257 & 7.07 & 25.26             & 0.7634 & 0.3009 & 6.13 \\
DASR$^2$~\cite{wang2021unsupervised}        & 31.15          & 0.8840 & 0.2187 & 7.94  & 26.95           & 0.7560 & 0.3357 & 7.26 & 27.14           & 0.7268 & 0.4344 & 7.24 & 24.79             & 0.7482 & 0.3097 & 6.44 \\
BSRNet~\cite{zhang2021designing}          & 29.99          & 0.8617 & 0.2474 & 8.81  & 27.03           & 0.7457 & 0.3649 & 7.21 & 26.75           & 0.7071 & 0.4531 & 7.40 & 24.57             & 0.7372 & 0.3123 & 6.07 \\
BSRGAN~\cite{zhang2021designing}          & 27.84          & 0.8105 & 0.1732 & 6.01  & 25.75           & 0.6967 & 0.2484 & 4.62 & 25.60           & 0.6569 & 0.2914 & 4.37 & 23.34             & 0.6954 & 0.2325 & 4.33 \\
Real-ESRNet~\cite{wang2021real}     & 28.26          & 0.8451 & 0.2503 & 10.76 & 26.19           & 0.7322 & 0.3722 & 7.27 & 26.34           & 0.6990 & 0.4616 & 7.52 & 23.72             & 0.7217 & 0.3246 & 6.31 \\
Real-ESRGAN~\cite{wang2021real}     & 25.35          & 0.7736 & 0.2182 & 5.69  & 24.06           & 0.6614 & 0.2805 & 4.22 & 24.27           & 0.6176 & 0.3178 & 3.70 & 21.19             & 0.6449 & 0.2467 & 4.19 \\
KOALAnet~\cite{kim2021koalanet}        & 30.44          & 0.8908 & 0.1934 & 7.77  & 27.69           & 0.7886 & 0.3139 & 6.88 & 27.26           & 0.7502 & 0.4034 & 6.93 & 24.98             & 0.7711 & 0.2768 & 5.94 \\
DCLS~\cite{luo2022deep}            & 32.44          & 0.9029 & 0.1942 & 7.77  & 28.68           & 0.7988 & 0.2980 & 6.47 & 27.79           & 0.7532 & 0.3888 & 6.63 & 26.50             & 0.8070 & 0.2322 & 5.77 \\
CMOS~\cite{chen2023better}            & 29.54          & 0.8609 & 0.2394 & 8.78  & 24.05           & 0.6430 & 0.4306 & 7.19 & 26.46           & 0.7056 & 0.4668 & 7.37 & 24.02             & 0.7166 & 0.3672 & 6.92 \\
ASBSR~\cite{weng2024best}           & 30.37          & 0.8792 & 0.2057 & 9.32  & 26.54           & 0.7505 & 0.3303 & 7.44 & 26.06           & 0.7146 & 0.4230 & 7.55 & 24.41             & 0.7401 & 0.3213 & 6.58 
\end{tblr}
\end{adjustbox}
\end{table}

\subsection{Image Quality Assessment}
\label{subsec:analysis-iqa}
\begin{figure}[t]
\centering
\includegraphics[width=0.7\textwidth]{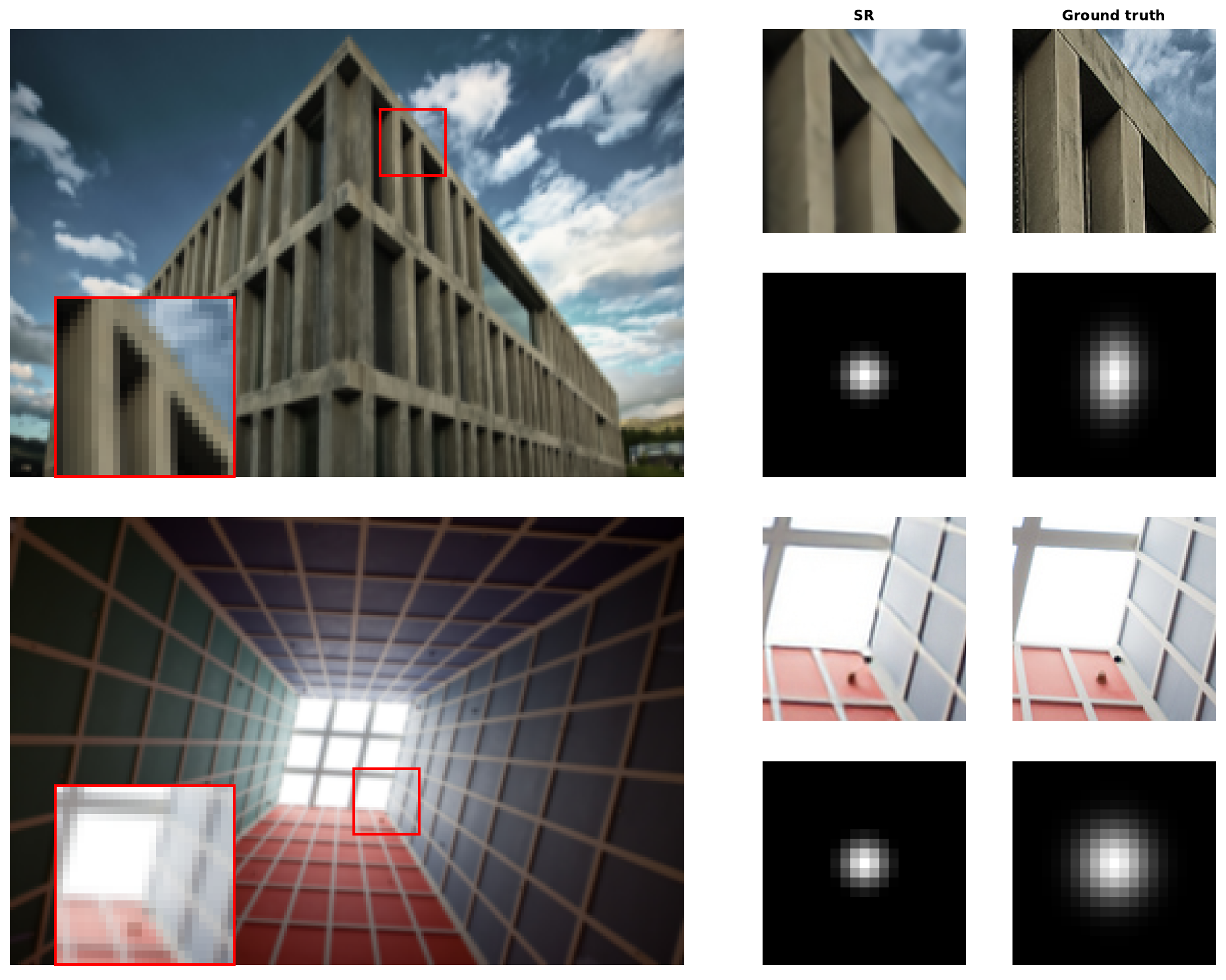}
\caption{SR outputs and the corresponding predicted kernels from MANet. Despite achieving relatively low PSNR and SSIM values, MANet produces perceptually pleasing results, suggesting that distortion metrics alone may not fully reflect visual quality.} \label{fig:manet-results}
\end{figure}

Tab.~\ref{tab:quantitative-isotropic} presents a quantitative comparison among methods under MATLAB bicubic downsampling with isotropic Gaussian blur. Most SR methods outperform bicubic baseline in terms of LPIPS and NIQE, which better reflect human perceptual quality (see Sec.~\ref{subsec:image-quality-assessment}). DCLS achieves the best performance in PSNR and SSIM, surpassing the second-best method (i.e., DAN) by 0.29--0.96\,dB in PSNR and 0.0030--0.0262 in SSIM. In contrast, GAN-based methods perform better in LPIPS and NIQE, outperforming DCLS in LPIPS by 10.81--25.05\,\%. This observation suggests that GAN-based methods prioritize perceptual quality over pixel-wise fidelity. Notably, although MANet achieves significantly lower PSNR and SSIM under the MATLAB bicubic, it obtains competitive performance on LPIPS and NIQE, even yielding a 1.56\,\% lower NIQE than DCLS on Urban100. The qualitative results are shown in Fig.~\ref{fig:manet-results}, MANet produces visually pleasing images, highlighting the necessity of perceptual metrics in IQA.

\begin{figure}[!t]
\centering
\includegraphics[width=0.9\textwidth]{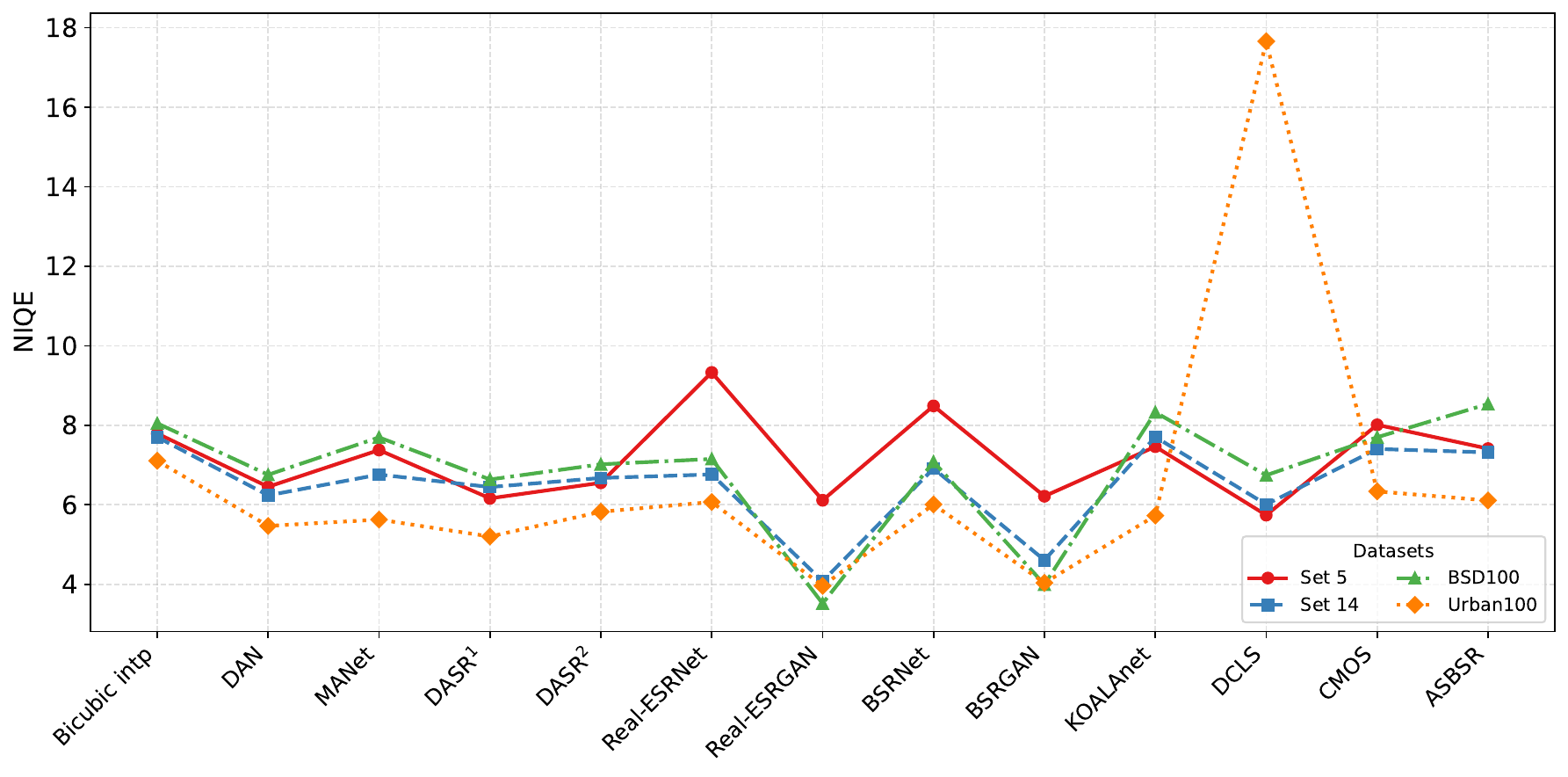}
\caption{NIQE comparison under OpenCV bicubic. DASR is trained with isotropic and anisotropic Gaussian kernels, denoted as DASR$^1$ and DASR$^2$, respectively. DCLS is a clear outlier on the Urban100 dataset, exhibiting an unusually higher NIQE value than other methods.} \label{fig:niqe-across-datasets}
\end{figure}

\begin{figure}[!t]
\centering
\includegraphics[width=1\textwidth]{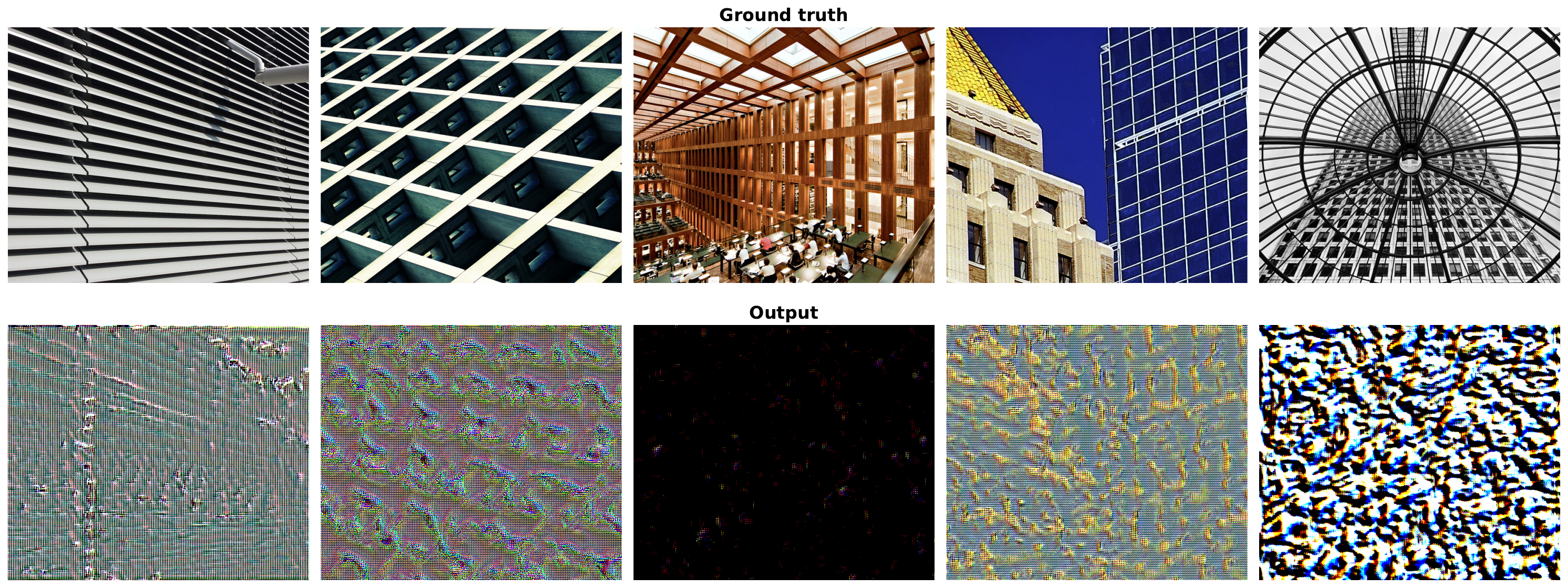}
\caption{Sample images from the Urban100 dataset illustrating numerical overflow artifacts in outputs produced by DCLS. The reconstructed images are completely corrupted by noise patterns that obscure the image content.} \label{fig:dcls-results}
\end{figure}

Fig.~\ref{fig:niqe-across-datasets} shows the NIQE scores under the OpenCV downsampling. Most methods achieve satisfactory performance consistent with natural image statistics, except for DCLS. In particular, DCLS exhibits an abnormally high score on the Urban100 dataset (exceeding 16 in NIQE). Since OpenCV bicubic produces sharper images than the MATLAB implementation, the DPCAB~\cite{luo2022deep} module in DCLS amplifies feature values exessively. Consequently, the SR outputs exhibit numerical overflow artifacts, causing unexpected colors as illustrated in Fig.~\ref{fig:dcls-results}. This behavior is not clearly reflected in PSNR, SSIM, or LPIPS, but can be detected by NIQE, highlighting its effectiveness in performance evaluation.

\begin{mdframed}[style=mpdframe,frametitle=Findings -- RQ3]
Each metric offers a distinct perspective on IQA. Distortion metrics (i.e., PSNR and SSIM) are appropriate for applications requiring high pixel-level fidelity, such as medical imaging. Conversely, perceptual metrics (i.e., LPIPS and NIQE) are more effective at evaluating natural images. Combining both types of metrics enables a more comprehensive and balanced evaluation of the trade-off between distortion and perception.
\end{mdframed}

% %%%%%%%%%%%%%%%%%%%%%%%%%%%%%%%%%%%%
\subsection{Model Efficiency}
\label{subsec:analysis-model-efficiency}
\begin{figure}[t]
\centering
\includegraphics[width=1\textwidth]{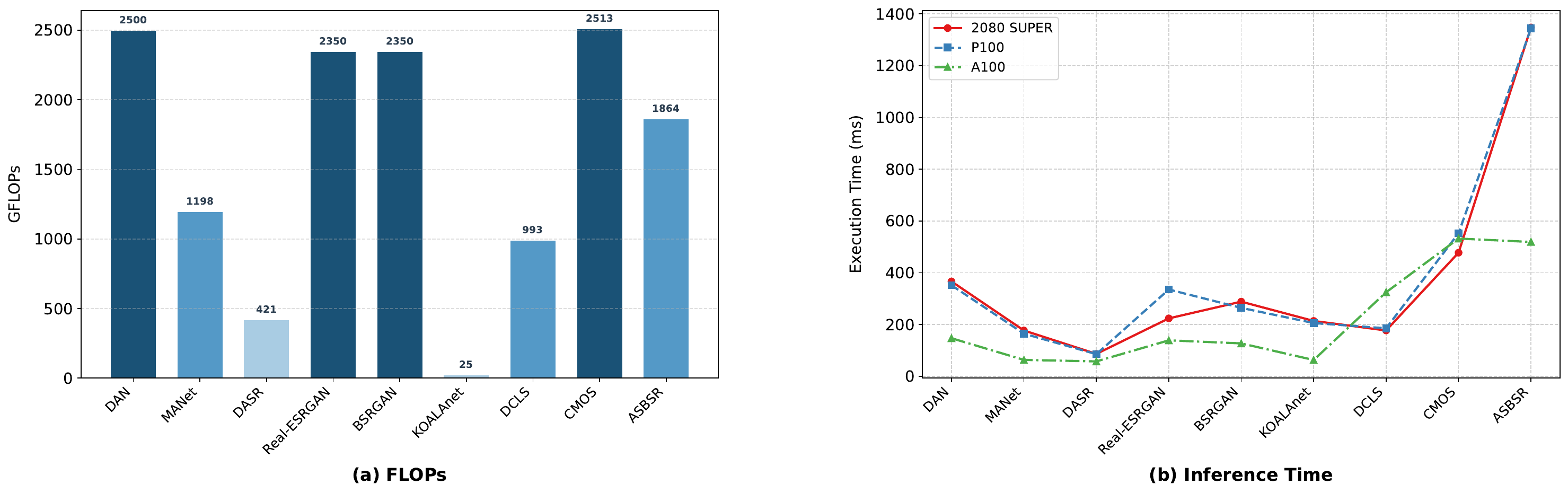}
\caption{Illustration of FLOPs and inference time comparison among methods. All measurements are reported for a $256\times 256\times 3$ input. Based on FLOPs, methods can be categorized into three groups, including high (dark bars), medium (lighter bars), and low (lightest bars) computational cost. Despite belong to the medium-complexity group, ASBSR exhibits the highest inference time across all three hardware platforms comapred to other methods.
} \label{fig:complexity-comparison}
\end{figure}

\textbf{FLOPs.} Fig.~\ref{fig:complexity-comparison}(a) illustrates considerable variation in FLOPs across the evaluated methods. In particular, the CMOS solution has the highest FLOPs due to its complex architecture. Moreover, as a multi-scale network, it requires multiple processing stages and substantial computation. DAN also belongs to the high computational cost category since it iteratively optimizes the restorer and the estimator, resulting in the high number of FLOPs. Real-ESRGAN and BSRGAN employ the same heavy backbone proposed in~\cite{wang2018esrgan}, leading to identical FLOPs. Conversely, KOALAnet outperforms the other methods in terms of computational complexity, achieving the lowest number of FLOPs. This efficiency can be attributed to the dynamic local filtering operators~\cite{jia2016dynamic}. By applying local kernels independently across channels, similar to depthwise convolution, the computational cost is significantly reduced compared to standard convolutions.

% \begin{figure}[t]
% \centering
% \includegraphics[width=0.8\textwidth]{figures/FLOPs_comparison.pdf}
% \caption{Illustration of FLOPs comparison between methods. It can be categorized into three groups, including high (dark bars), medium (lighter bars), and low (lightest bars) computational cost.
% } \label{fig:flops-comparison}
% \end{figure}

% \begin{figure}[!t]
% \centering
% \includegraphics[width=0.8\textwidth]{figures/inference_time_comparison.pdf}
% \caption{Inference time comparison among methods on three hardware platforms.}
% \label{fig:inference-time-comparison}
% \end{figure}

\vspace{0.3em}
\noindent\textbf{Inference time.} The inference time of methods across hardware platforms is shown in Fig.~\ref{fig:complexity-comparison}(b). The difference in execution time between the Tesla P100 and RTX 2080 SUPER is marginal, since their number of CUDA cores do not differ appreciably\footnote{See Tab.~2 in the SM for detailed GPU specifications.}. However, the Tesla P100 does not support tensor cores, leading to slower performance than the RTX 2080 SUPER in cases requiring half-precision or mixed-precision computation. For example, the execution time of Real-ESRGAN on the Tesla P100 is approximately 111.59\,ms slower than that on the RTX 2080 SUPER, as it adopts half-precision (i.e., FP16) during inference. Notably, ASBSR exhibits the longest abnormal inference time although it belongs to the medium FLOPs group. This can be explained by the LTE~\cite{lee2022local} module in its architecture, which employs a nested loop to predict the output from four neighboring features, forcing the computation to be executed sequentially. As a result, it cannot fully exploit the parallelism of GPUs, leading to unusually high inference time despite relatively low FLOPs.

In most cases, GPU A100 obtains superior execution time compared to other hardware platforms, excluding DCLS and CMOS. We conducted a code-level analysis to identify the root cause. Specifically, DCLS and CMOS repeatedly create a tensor on the CPU and transfer it to the CUDA device, which introduces severe communication overhead. Each data transfer step takes 6--7\,ms on the A100 GPU, whereas only 0.20--0.25\,ms is required on the RTX 2080 SUPER GPU in our experiments. Based on this observation, we create the tensor directly on CUDA, reducing the execution time from 324.35\,ms to 132.70\,ms for DCLS, and 531.79\,ms to 288.40\,ms for CMOS.

\begin{mdframed}[style=mpdframe,frametitle=Findings -- RQ4]
In general, inference time is not solely determined by FLOPs but is also influenced by hardware platform and software optimizations. However, FLOPs provide a relative measure of model efficiency, indicating whether a model fully utilizes GPU parallelism or suffers from a bottleneck. Therefore, both FLOPs and inference time are essential for evaluating model efficiency.
\end{mdframed}

%% file: sec/4_benchmarking_framework.tex
\begin{figure}[!t]
\centering
\includegraphics[width=1\textwidth]{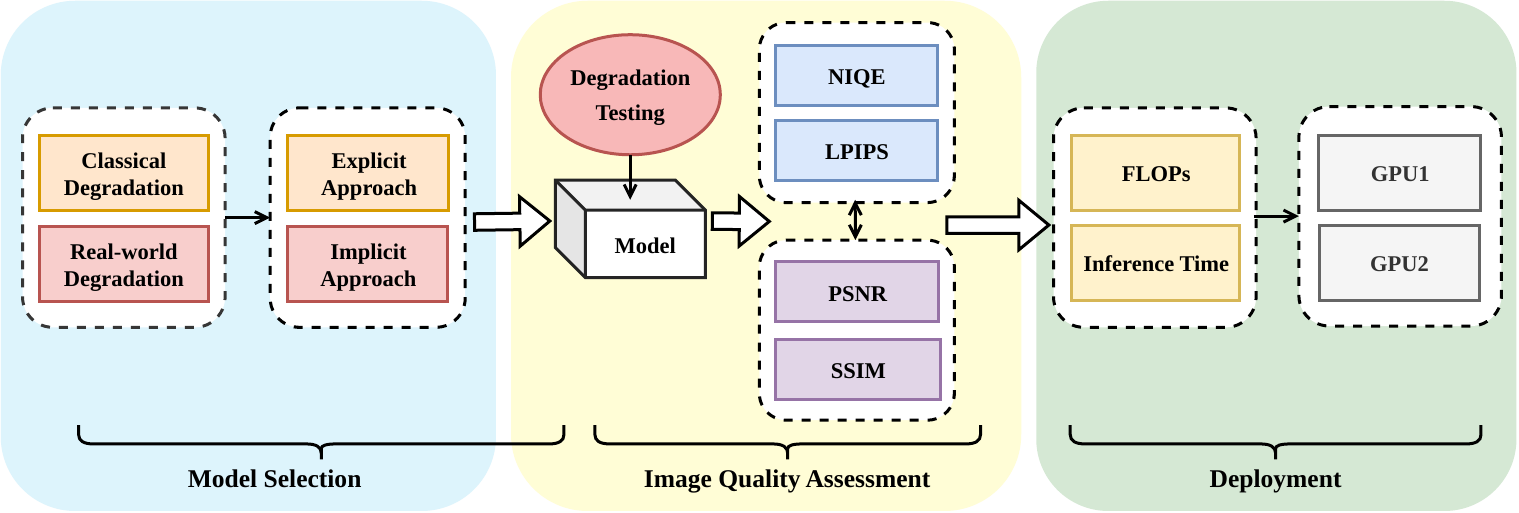}
\caption{Illustration of the proposed benchmarking framework for practical deployment. The framework summarizes how the findings of this study practical decision-making across model selection, image quality assessment, and deployment.}
\label{fig:benchmark-suite}
\end{figure}

\section{Constructing a Benchmarking Framework}
\label{sec:benchmark-suite}
Given the above findings, we identify key research gaps, which motivates the construction of a benchmarking framework. This framework can be applied to guide future research and practical deployment, as illustrated in Fig.~\ref{fig:benchmark-suite}. First, \textbf{Findings-RQ1} guides the selection of an appropriate model based on the degradation type. For instance, implicit methods such as BSRGAN and Real-ESRGAN outperform explicit methods under complex degradations. Thus, an incorrect choice of degradation estimation approach for a specific problem can lead to inferior results in subsequent phases. Second, assessing image quality can leverage Findings 2 and 3. \textbf{Findings-RQ2} provides degradation settings for evaluating the reconstruction capability of SR models, avoiding reliance on redundant benchmark settings. Moreover, as shown in Sec.~\ref{subsec:analysis-degradation-conditions}, our settings reveal the degradation overfitting phenomenon through MATLAB and OpenCV bicubic, allowing us to evaluate whether models remain stable across degradations. \textbf{Findings-RQ3} clarifies the strengths and weaknesses of distortion and perceptual metrics, facilitating domain-specific consideration of the trade-off between fidelity and visual perception. For example, evaluating only distortion metrics, as in prior studies (e.g., MANet), can cause incorrect assessments. Conversely, relying solely on perceptual metrics is also problematic, as models may produce hallucinated artifacts that prioritize visual quality but pose risks in medical or satellite imagery. Finally, the gap between academic research and real-world deployment also stems from computational efficiency. \textbf{Findings-RQ4} highlights that FLOPs and inference time play a significant role in software optimization and hardware selection. In particular, the absence of this aspect in previous studies (e.g., DCLS, CMOS, ASBSR) prevents the effective utilization of GPU parallelism, resulting in a major bottleneck in blind SR models. In short, if any of our findings is removed from the pipeline, the actual performance can drop significantly, potentially leading to failures in real-world applications.

% All four findings are essential for practical deployment, lacking of even one aspect could substantially impact the actual performance. Our benchmark suite provides 

%% file: sec/5_conclusion.tex
\section{Conclusion}
In this study, we conducted a systematic theoretical analysis and evaluation of numerous SOTA methods based on four main aspects, including degradation conditions, image quality assessment, degradation estimation, and model efficiency. These aspects are developed to overcome the limitations of prior studies and facilitate future research and real-world deployment. This is also the first study to consider model efficiency and hardware adaptability, which are essential for practical deployment. Therefore, our work not only provides an overview of performance evaluation for future research, but also introduces a benchmarking framework for applying SR models in real-world applications.

\begin{credits}
\subsubsection{\ackname} 
We acknowledge Ho Chi Minh City University of Technology (HCMUT), VNU-HCM for supporting this study. We also thank the High Performance Computing Laboratory (HPCLab) and Data Science Laboratory (DsciLab), HCMUT for supporting computational resources. Finally, we are grateful to Van-Giang~Trinh and anonymous reviewers for their thoughtful comments and suggestions.
\end{credits}

% \begin{credits}
% \subsubsection{\ackname} A bold run-in heading in small font size at the end of the paper is
% used for general acknowledgments, for example: This study was funded
% by X (grant number Y).

% \subsubsection{\discintname}
% It is now necessary to declare any competing interests or to specifically
% state that the authors have no competing interests. Please place the
% statement with a bold run-in heading in small font size beneath the
% (optional) acknowledgments,
% for example: The authors have no competing interests to declare that are
% relevant to the content of this article. Or: Author A has received research
% grants from Company W. Author B has received a speaker honorarium from
% Company X and owns stock in Company Y. Author C is a member of committee Z.
% \end{credits}

%% file: sec/appendix.tex
\supplementarytitle{Supplementary Material}

\begin{appendix}
\section{Additional Related Work}
In this section, we provide an overview of existing benchmarking studies for blind super-resolution (SR). These studies can be broadly classified into two categories, namely performance-centric and non-performance-centric approaches.

\vspace{0.3em}
\noindent\textbf{Performance-centric.} Studies in this category focus on providing a systematic evaluations that compare the performance aspects and limitations of SR methods. Thapa \textit{et al.}~\cite{thapa2016performance} conducted a comprehensive survey of SR techniques, including single-image super-resolution (SISR) and multi-frame SR. They, therefore, evaluated a wide range of SR methods. However, only PSNR and SSIM were adopted as evaluation metrics, and the number of test image was insufficient. Yang \textit{et al.}~\cite{yang2014single} presented a more detailed benchmark of evaluation metrics and testing datasets. Multiple classical SISR methods (e.g., statistical and learning-based approaches) were evaluated, with various full-reference metrics, and execution time reported. Nevertheless, the study lacks no-reference metrics, which are essential for real-world datasets without ground truth. Additionally, although execution time was reported, it was only presented in a table and was not further analyzed. In other works, \cite{van2007performance,dijk2012measuring} proposed evaluation techniques for multi-frame SR. Their evaluations cover a limited number of methods, and multi-frame SR falls outside the scope of this study. In recent years, de Santiago J{\'u}nior~\cite{de2023evaluating} presented a benchmark of a limited number of SR methods (i.e., five) on multi-domain datasets. However, the study focuses exclusively on no-reference metrics, which do not cover other important aspects of performance benchmarking. Moreover, the research questions addressed in this study do not investigate the key challenges that remain in SR. In conclusion, most of these assessments, conducted over a decade ago, are outdated and less relevant to current deep learning-based methods. Furthermore, most prior studies lack a comprehensive theoretical analysis of performance aspects, resulting in an incomplete performance evaluation.

\noindent\textbf{Non-performance-centric.}
Although studies in this category primarily propose new methods, they also compare performance with prior works in various experiments. However, their evaluations typically include a limited number of methods and report only PSNR and SSIM values. Another limitation is the lack of direct comparisons between state-of-the-art (SOTA) methods as shown in Tab.~\ref{tab:method-comparisons}. Due to their focus, these works also do not provide in-depth analysis of performance aspects, resulting in insufficient comparisons. Based on the above discussion, our study aims to address the limitations of prior work.

\begin{table}[t]
\centering
\caption{Summary of pairwise comparisons among methods.}
\label{tab:method-comparisons}
\begin{adjustbox}{max width=0.8\textwidth}
\begin{tblr}{
  row{1} = {Sprout},
  column{1} = {c},
  cell{1}{2} = {c},
  cell{2}{3} = {c},
  cell{2}{4} = {c},
  cell{2}{5} = {c},
  cell{2}{6} = {c},
  cell{2}{7} = {c},
  cell{2}{8} = {c},
  cell{2}{9} = {c},
  cell{2}{10} = {c},
  cell{2}{11} = {c},
  cell{3}{3} = {c},
  cell{3}{4} = {c},
  cell{3}{5} = {c},
  cell{3}{6} = {c},
  cell{3}{7} = {c},
  cell{3}{8} = {c},
  cell{3}{9} = {c},
  cell{3}{10} = {c},
  cell{3}{11} = {c},
  cell{4}{3} = {c},
  cell{4}{4} = {c},
  cell{4}{5} = {c},
  cell{4}{6} = {c},
  cell{4}{7} = {c},
  cell{4}{8} = {c},
  cell{4}{9} = {c},
  cell{4}{10} = {c},
  cell{4}{11} = {c},
  cell{5}{3} = {c},
  cell{5}{4} = {c},
  cell{5}{5} = {c},
  cell{5}{6} = {c},
  cell{5}{7} = {c},
  cell{5}{8} = {c},
  cell{5}{9} = {c},
  cell{5}{10} = {c},
  cell{5}{11} = {c},
  cell{6}{3} = {c},
  cell{6}{4} = {c},
  cell{6}{5} = {c},
  cell{6}{6} = {c},
  cell{6}{7} = {c},
  cell{6}{8} = {c},
  cell{6}{9} = {c},
  cell{6}{10} = {c},
  cell{6}{11} = {c},
  cell{7}{3} = {c},
  cell{7}{4} = {c},
  cell{7}{5} = {c},
  cell{7}{6} = {c},
  cell{7}{7} = {c},
  cell{7}{8} = {c},
  cell{7}{9} = {c},
  cell{7}{10} = {c},
  cell{7}{11} = {c},
  cell{8}{3} = {c},
  cell{8}{4} = {c},
  cell{8}{5} = {c},
  cell{8}{6} = {c},
  cell{8}{7} = {c},
  cell{8}{8} = {c},
  cell{8}{9} = {c},
  cell{8}{10} = {c},
  cell{8}{11} = {c},
  cell{9}{3} = {c},
  cell{9}{4} = {c},
  cell{9}{5} = {c},
  cell{9}{6} = {c},
  cell{9}{7} = {c},
  cell{9}{8} = {c},
  cell{9}{9} = {c},
  cell{9}{10} = {c},
  cell{9}{11} = {c},
  cell{10}{3} = {c},
  cell{10}{4} = {c},
  cell{10}{5} = {c},
  cell{10}{6} = {c},
  cell{10}{7} = {c},
  cell{10}{8} = {c},
  cell{10}{9} = {c},
  cell{10}{10} = {c},
  cell{10}{11} = {c},
  hlines = {dotted},
  vline{2-11} = {-}{},
  hline{1-2,11} = {-}{solid},
}
\textbf{Year} & \textbf{Method}                                   & DAN                   & MANet                 & DASR                  & BSRGAN                & Real-ESRGAN           & KOALAnet              & DCLS                  & CMOS                  & ASBSR                 \\
2020          & DAN~\cite{huang2020unfolding}    & \cmark & \xmark & \xmark & \xmark & \xmark & \xmark & \xmark & \xmark & \xmark \\
2021          & MANet~\cite{liang2021mutual}     & \xmark & \cmark & \xmark & \xmark & \xmark & \xmark & \xmark & \xmark & \xmark \\
2021          & DASR~\cite{wang2021unsupervised} & \xmark & \xmark & \cmark & \xmark & \xmark & \xmark & \xmark & \xmark & \xmark \\
2021          & BSRGAN~\cite{zhang2021designing} & \xmark & \xmark & \xmark & \cmark & \xmark & \xmark & \xmark & \xmark & \xmark \\
2021          & Real-ESRGAN~\cite{wang2021real}  & \cmark & \xmark & \xmark & \cmark & \cmark & \xmark & \xmark & \xmark & \xmark \\
2021          & KOALAnet~\cite{kim2021koalanet}  & \xmark & \xmark & \xmark & \xmark & \xmark & \cmark & \xmark & \xmark & \xmark \\
2022          & DCLS~\cite{luo2022deep}          & \cmark & \xmark & \xmark & \xmark & \xmark & \xmark & \cmark & \xmark & \xmark \\
2023          & CMOS~\cite{chen2023better}       & \cmark & \cmark & \xmark & \xmark & \xmark & \cmark & \cmark & \cmark & \xmark \\
2024          & ASBSR~\cite{weng2024best}        & \xmark & \xmark & \xmark & \xmark & \xmark & \xmark & \cmark & \xmark & \cmark 
\end{tblr}
\end{adjustbox}
\end{table}

\section{Experimental Setup}
\subsection{Training Setup}
We conduct a comprehensive benchmark of various SOTA methods, including DAN~\cite{huang2020unfolding}, DASR~\cite{wang2021unsupervised}, MANet~\cite{liang2021mutual}, BSRNet/BSRGAN~\cite{zhang2021designing}, Real-ESRNet/Real-ESRGAN~\cite{wang2021real}, KOALAnet~\cite{kim2021koalanet}, DCLS~\cite{luo2022deep}, CMOS~\cite{chen2023better}, and ASBSR~\cite{weng2024best}. All source code and training conditions are provided by the authors. Note that, DASR was trained with two settings isotropic and anisotropic Gaussian kernel, denoted as DASR$^1$ and DASR$^2$, respectively.

\subsection{Evaluation Setup}
In this work, four standard datasets are adopted for benchmarking, including Set5~\cite{bevilacqua2012low}, Set14~\cite{zeyde2010single}, BSD100~\cite{martin2001database}, and Urban100~\cite{huang2015single}. These datasets contain high-resolution (HR) images with diverse visual content and rich structural details, making them suitable for evaluating SR methods. For image quality assessment (IQA), PSNR and SSIM are computed using scikit-image~\cite{van2014scikit} in the Y channel of the YCbCr color space, while LPIPS and NIQE are obtained using PyIQA~\cite{pyiqa} in the RGB color space. Since the human visual system is more sensitive to luminance (i.e., Y channel) than chrominance~\cite{roop2024cfa}, evaluating only the Y channel provides a more reliable approximation of human perceptual quality. In addition, we evaluate model efficiency by measuring FLOPs and inference time on three hardware platforms NVIDIA RTX 2080 SUPER, NVIDIA Tesla P100, and NVIDIA A100. The hardware details are listed in Tab.~\ref{tab:gpu-comparison}. Computational complexity is reported in GFLOPs and measured using the PyTorch profiler (v2.5.0). An input size of $256\times256$ is used to ensure consistency when measuring FLOPs and inference time.

\begin{table}[!t]
\centering
\caption{Technical specifications of representative GPUs.}
\label{tab:gpu-comparison}
\begin{adjustbox}{max width=0.85\textwidth}
\begin{tblr}{
  column{even} = {c},
  column{3} = {c},
  hlines = {dotted},
  hline{1,9} = {-}{solid,0.08em},
  hline{2} = {-}{solid,0.05em},
}
\textbf{Specification} & \textbf{RTX 2080 SUPER} & \textbf{Tesla P100}   & \textbf{A100}    \\
Architecture           & Turing (12 nm)          & Pascal (16 nm)        & Ampere (7 nm)         \\
VRAM                   & 8 GB GDDR6              & 16 GB HBM2            & 40 GB HBM2           \\
Bandwidth              & 496 GB/s                & 732 GB/s              & 1555 GB/s             \\
CUDA Cores             & 3072                    & 3584                  & 6912                  \\
Tensor Cores           & 384                     & 0                     & 432                   \\
FP32 Throughput        & 11.15 TFLOPS            & 9.53 TFLOPS            & 19.49 TFLOPS           \\
TF32 Support      & \xmark   & \xmark & \cmark \\        
\end{tblr}
\end{adjustbox}
\end{table}

All experiments are conducted at a scale factor of $\times4$, using fixed $\sigma$ value for both isotropic and anisotropic Gaussian kernels. We adopt a fixed scale factor of $\times4$ since we believe it represents a general case for other scale factors such as $\times2$ and $\times3$. Furthermore, it constitutes a more challenging setting, as larger scaling factor expresses higher information loss, which increases the difficulty of image reconstruction. Testing across multiple scales would lead to redundant experiments, an issue that prior studies~\cite{wang2021unsupervised,liang2021flow,yue2022blind} have encountered. Detailed evidence will be presented in the next section. Similarly, rather than evaluating across multiple $\sigma$ values, we set $\sigma=1.6$ for isotropic Gaussian kernels and $\sigma_1=0.6$, $\sigma_2=3.0$, $\theta=\pi/4$ for anisotropic Gaussian kernels. The larger $\sigma$ values typically lead to more severe degradation, consequently lower model performance, and vice versa. Thus, a single representative setting is adopted to maintain consistency throughout the experiments.

\section{Extended Experimental Results}
\begin{figure}[t]
\centering
\includegraphics[width=1\textwidth]{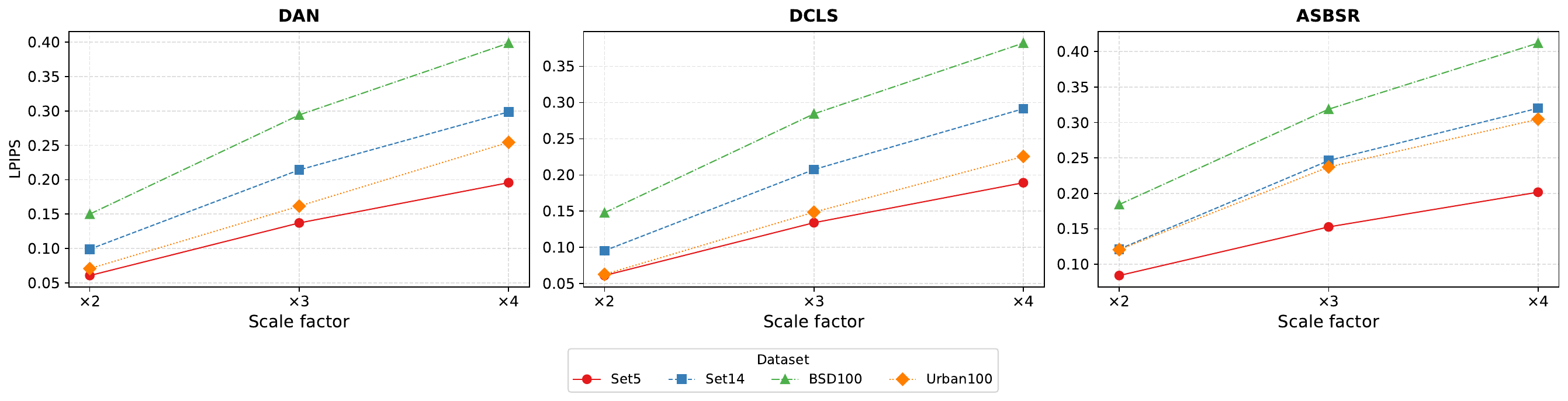}
\caption{LPIPS of DAN, DCLS, and ASBSR across different scale factors, showing an approximately linear trend. This suggests that evaluating only one scale factor is sufficient to infer the results for the remaining scale factors.}
\label{fig:multiscale-lpips}
\end{figure}

\textbf{Scale Factors.} In this experiment, we aim to demonstrate that presenting results at a single scaling factor is sufficient to provide a general result. Hence, we compare the performance of DAN~\cite{huang2020unfolding}, DCLS~\cite{luo2022deep}, and ASBSR~\cite{weng2024best} under three scale factors, including $\times2$, $\times3$, and $\times4$. Besides, we employ LPIPS~\cite{zhang2018unreasonable} for this experiment since it better correlates with human perception than PSNR or SSIM, as discussed in Sec.~2.2 of the main paper. Consequently, changes in LPIPS values more directly reflect perceptual differences. As shown in Fig.~\ref{fig:multiscale-lpips}, 
LPIPS attains the highest values (i.e., poorer performance) at scale factor $\times4$, whereas it reaches the lowest value at $\times2$ across three methods. Notably, LPIPS exhibits a near-linear trend across four datasets, indicating that the performance of SR models at one scale factor can be predicted from other factors. Therefore, evaluating model performance across multiple scale factors in previous works is redundant.

\begin{figure}[!t]
\centering
\includegraphics[width=1\textwidth]{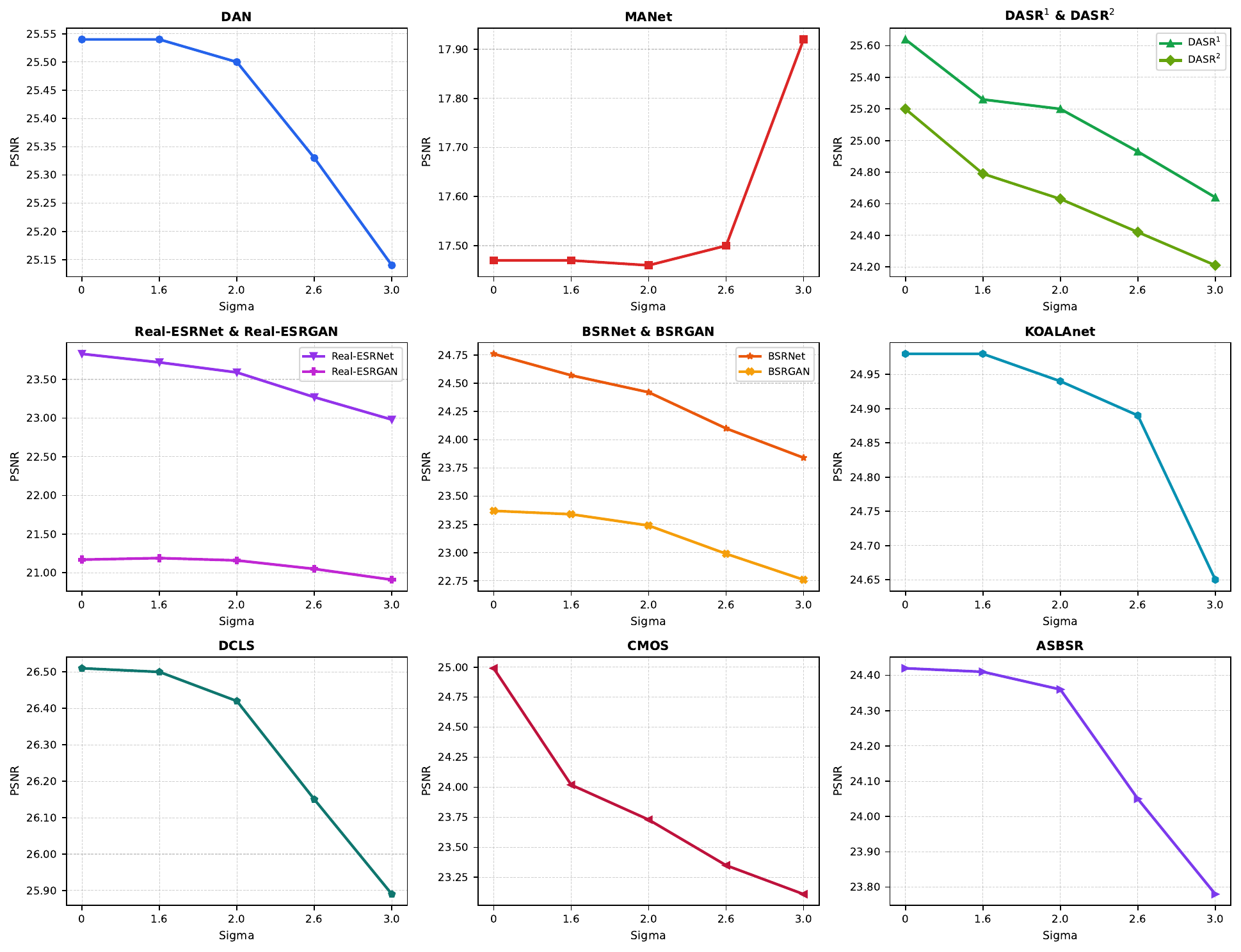}
\caption{PSNR of different SR methods across varying blur kernel $\sigma$ values. PSNR generally decreases as the blur kernel $\sigma$ increases, except for MANet. DASR is trained with isotropic and anisotropic Gaussian kernels, denoted by DASR$^1$ and DASR$^2$.}
\label{fig:multisigma-psnr}
\end{figure}

\begin{figure}[!t]
\centering
\includegraphics[width=1\textwidth]{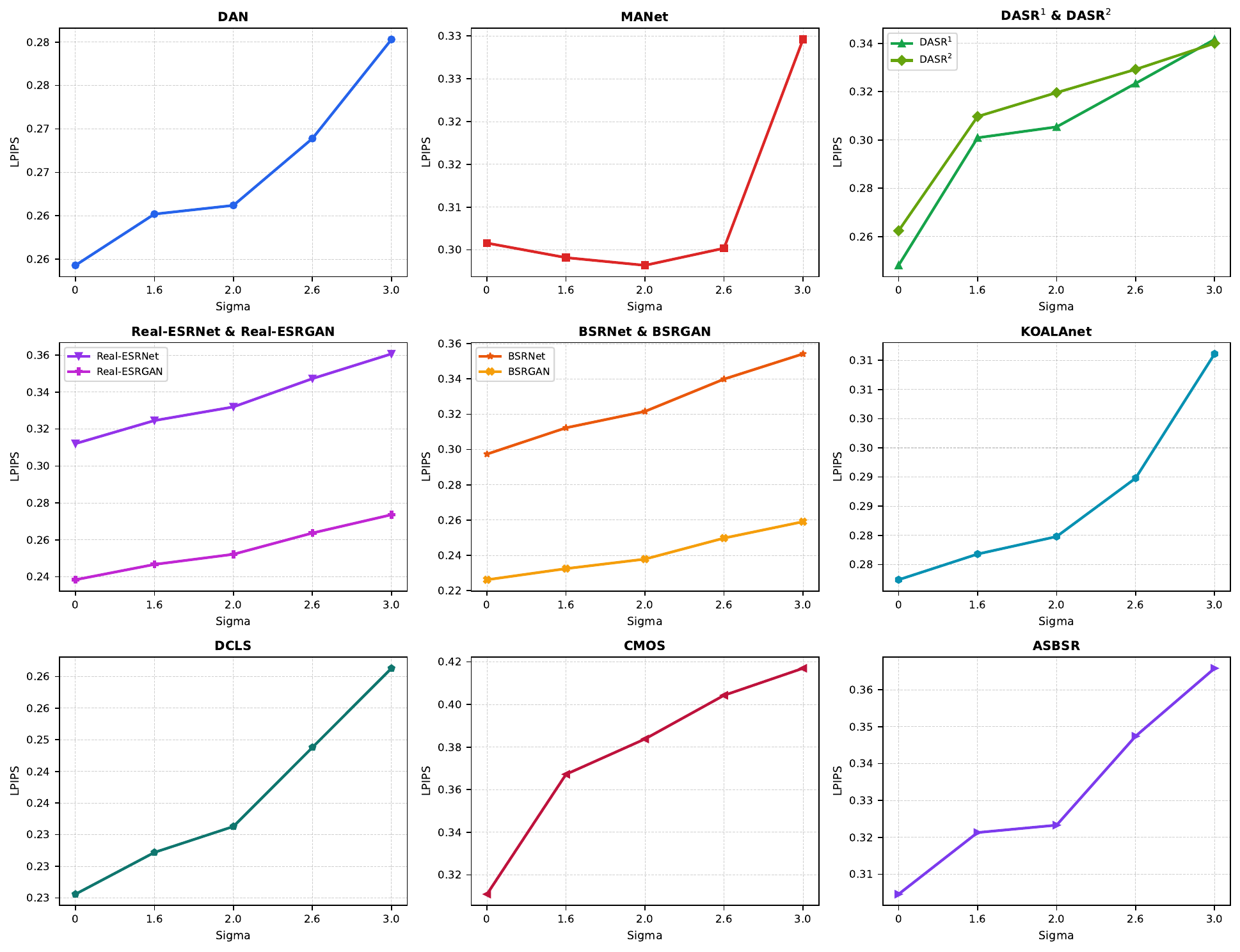}
\caption{LPIPS across multiple $\sigma$ values of SR methods. LPIPS increases as the blur kernel $\sigma$ increases. DASR is trained with isotropic and anisotropic Gaussian kernels, denoted by DASR$^1$ and DASR$^2$.}
\label{fig:multisigma-lpips}
\end{figure}

\vspace{0.3em}
\noindent\textbf{Blur Parameters.} Figs.~\ref{fig:multisigma-psnr} and~\ref{fig:multisigma-lpips} illustrate PSNR and LPIPS across multiple $\sigma$ values of isotropic Gaussian blur kernels, respectively. From these figures, we observe that higher $\sigma$ values consistently result in lower PSNR and higher LPIPS. This suggests that model performance at one $\sigma$ value can be partially estimated from other $\sigma$ values, similar to the scale factor case. However, MANet exhibits a different trend from others, as it produces unreliable PSNR values (see Secs.~3.1 and~3.2 in the main paper).

\begin{figure}[!t]
\centering
\includegraphics[width=\textwidth]{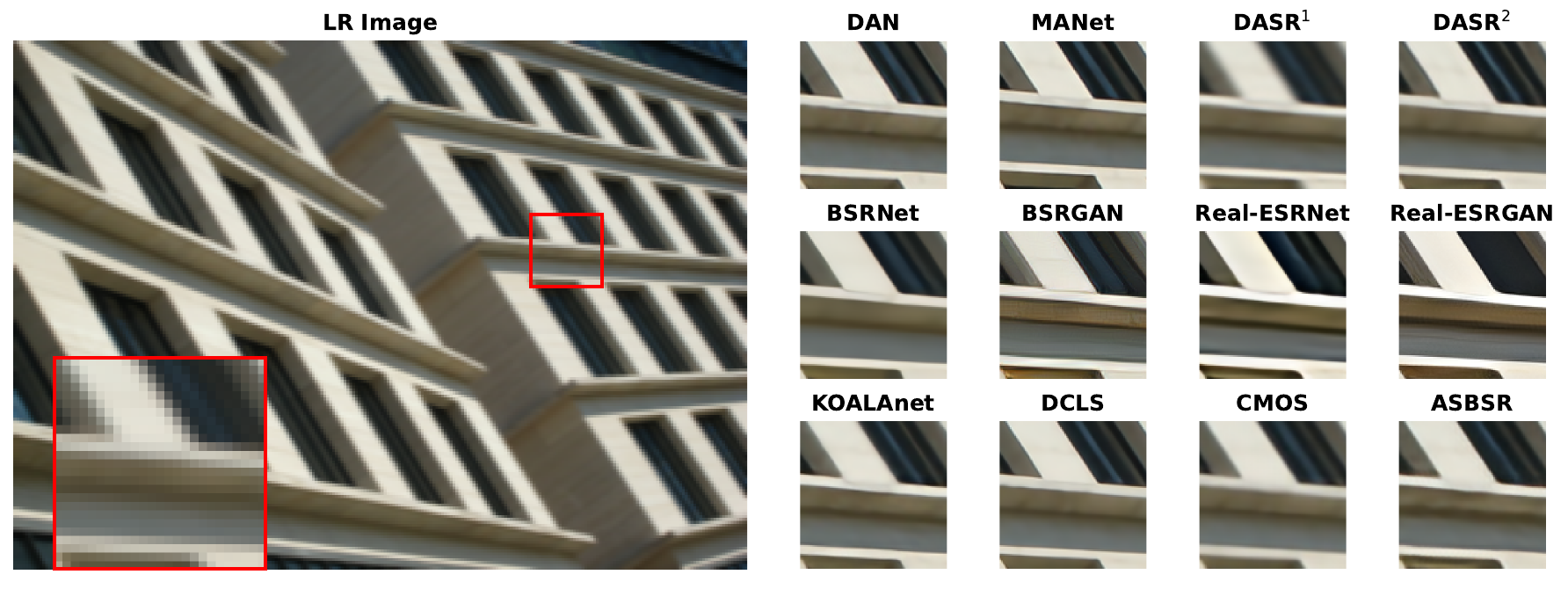}
\includegraphics[width=\textwidth]{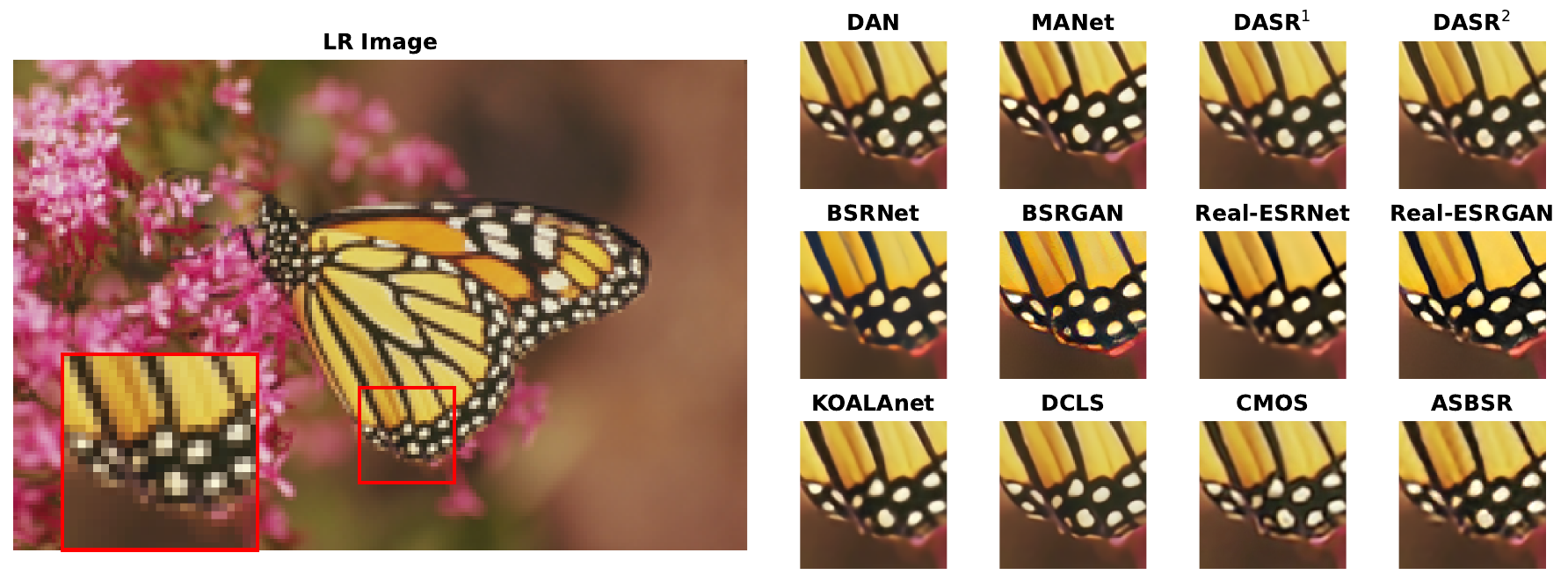}
\caption{Qualitative comparison of SR methods on Urban100 (top) and Set14 (bottom). DASR is trained with isotropic and anisotropic Gaussian kernels, denoted by DASR$^1$ and DASR$^2$. Training with more complex degradations also improves perceptual quality under simpler degradation settings.}
\label{fig:qualitative-comparison}
\end{figure}

\noindent\textbf{Qualitative Results.} We provide a qualitative comparison of all aforementioned SR methods in Fig.~\ref{fig:qualitative-comparison}. In general, these methods produce visually pleasing results under MATLAB bicubic downsampling, which is consistent with the quantitative results presented in Sec.~3 of the main paper. GAN-based methods generate sharper images than other approaches, aligning with their superior performance on the LPIPS metric. We note that these GAN-based methods are trained on complex and random degradation models. In contrast, DASR$^1$, trained on isotropic Gaussian blur, produces blurrier results than DASR$^2$, which is trained on anisotropic Gaussian blur. This implies that training under more complex degradation conditions improves model generalization, even in relatively simple settings such as MATLAB bicubic downsampling.

\end{appendix}